\documentclass[10pt,journal,compsoc]{IEEEtran}
\renewcommand{\baselinestretch}{0.98}
\ifCLASSOPTIONcompsoc
  \usepackage[nocompress]{cite}
\else
  \usepackage{cite}
\fi

\usepackage{graphicx}
\usepackage{comment}
\usepackage{amsmath,amssymb}

\usepackage{multirow}
\usepackage{multicol}
\usepackage{floatrow}
\usepackage[noend]{algpseudocode}
\usepackage{algorithmicx,algorithm}
\usepackage{bbding}

\usepackage{soul,tikz,color,xcolor,hyperref}
\usepackage{subfigure}
\usepackage{booktabs}
\usepackage{makecell}
\usepackage{xspace}

\definecolor{lime}{HTML}{A6CE39}
\DeclareRobustCommand{\orcidicon}{%
    \begin{tikzpicture}
    \draw[lime, fill=lime] (0,0) 
    circle [radius=0.16] 
    node[white] {{\fontfamily{qag}\selectfont \tiny ID}};    \draw[white, fill=white] (-0.0625,0.095) 
    circle [radius=0.007];    \end{tikzpicture}
    \hspace{-2mm}}
\foreach \x in {A, ..., Z}{%
    \expandafter\xdef\csname orcid\x\endcsname{\noexpand\href{https://orcid.org/\csname orcidauthor\x\endcsname}{\noexpand\orcidicon}}
    }

\usepackage{longtable}
\usepackage{array}
\usepackage{placeins}
\newcommand{\todo}[1]{\textcolor{red}{[TODO: #1]}}

\newcommand{\draftinput}[1]{\IfFileExists{#1.tex}{\input{#1}}{\todo{Section under preparation.}}}
\usepackage{xr}

\begin{document}
\title{A population-scale multimodal atlas reveals the information boundaries of skin imaging}
\author{Xinyuan~Zhang$^{1,\dagger}$, Haowei~Chen$^{2,\dagger}$,
Kun~Qin$^{3}$, Yujin~Zhang$^{4}$, Liang~Zhang$^{5}$,
and Juexiao~Zhou$^{1,*}$%
\IEEEcompsocitemizethanks{%
\IEEEcompsocthanksitem $^{1}$School of Data Science, The Chinese University of Hong Kong, Shenzhen, Guangdong 518172, China.
\IEEEcompsocthanksitem $^{2}$School of Systems Science and Engineering, Sun Yat-sen University, Guangzhou 510275, China.
\IEEEcompsocthanksitem $^{3}$Endymed Intelligent Manufacturing (Shanghai) Technology Co., Ltd., Shanghai, China.
\IEEEcompsocthanksitem $^{4}$Shanghai XingYan Medical Technology Co., Ltd., Shanghai, China.
\IEEEcompsocthanksitem $^{5}$Lifotronic Technology Co., Ltd., Shenzhen, China.
\IEEEcompsocthanksitem $^{\dagger}$Xinyuan Zhang and Haowei Chen contributed equally.
\IEEEcompsocthanksitem $^{*}$Correspondence to Juexiao Zhou (\href{mailto:juexiao.zhou@gmail.com}{juexiao.zhou@gmail.com}).
}}
\IEEEtitleabstractindextext{
\begin{abstract}
Polarized-light photography distinguishes surface reflection from subsurface scattering in studies of skin gloss and facial erythema, while ultraviolet (UV) imaging enhances epidermal pigment contrast and reveals follicular porphyrin fluorescence. Deep neural networks can synthesize these views from a standard RGB photograph, but which skin measurements they preserve remains unclear. Here, we constructed the Skin Image Information Boundary Atlas (SIIBA) using paired RGB, parallel-polarized (PLH), cross-polarized (PLV), and UV images from 109,489 individuals. RGB shared more pixel-level information with either polarized modality than with UV. Across estimator settings, image resolutions, and skin-tone strata, RGB--UV mutual information was lowest in porphyrin regions, intermediate in UV-spot regions, and highest in the remaining valid skin. Five models spanning convolutional, transformer, and diffusion architectures all showed lower full-face errors and closer agreement with measured regional mean intensities for PLH and PLV than for UV. UV errors were highest in porphyrin regions even after rigid translation correction. For regional mean UV intensity, the intraclass correlation coefficient (ICC) reached 0.874 in the forehead green channel with Multi-target U-Net. Yet porphyrin count agreement was low (ICC, 0.014--0.161), fluorescence burden was poorly recovered, and spot localization recall was only 0.018--0.092 within five pixels. Among the 80\% of captures with the lowest mean full-face predictive uncertainty for each model, mean absolute count error was 4.8--23.1\% lower for porphyrin spots and 3.0--9.1\% lower for UV spots than across all eligible captures. In those same images, local intensity error fell in UV-spot regions and rose slightly in porphyrin regions. These findings support RGB-based reconstruction of polarized-light images and estimation of mean UV intensity in selected facial regions. Uncertainty screening can identify groups of images with lower count error, but reliable quantification and localization of follicular porphyrin fluorescence still require direct UV imaging.

\end{abstract}
}
\maketitle
\IEEEdisplaynontitleabstractindextext
\section{Introduction}\label{sec:intro}
\begin{figure*}[p]
\ifdefined\RawFloats\RawFloats\fi
\begin{minipage}[t][\dimexpr\textheight-2pt\relax][t]{\textwidth}
\centering
\includegraphics[width=\linewidth]{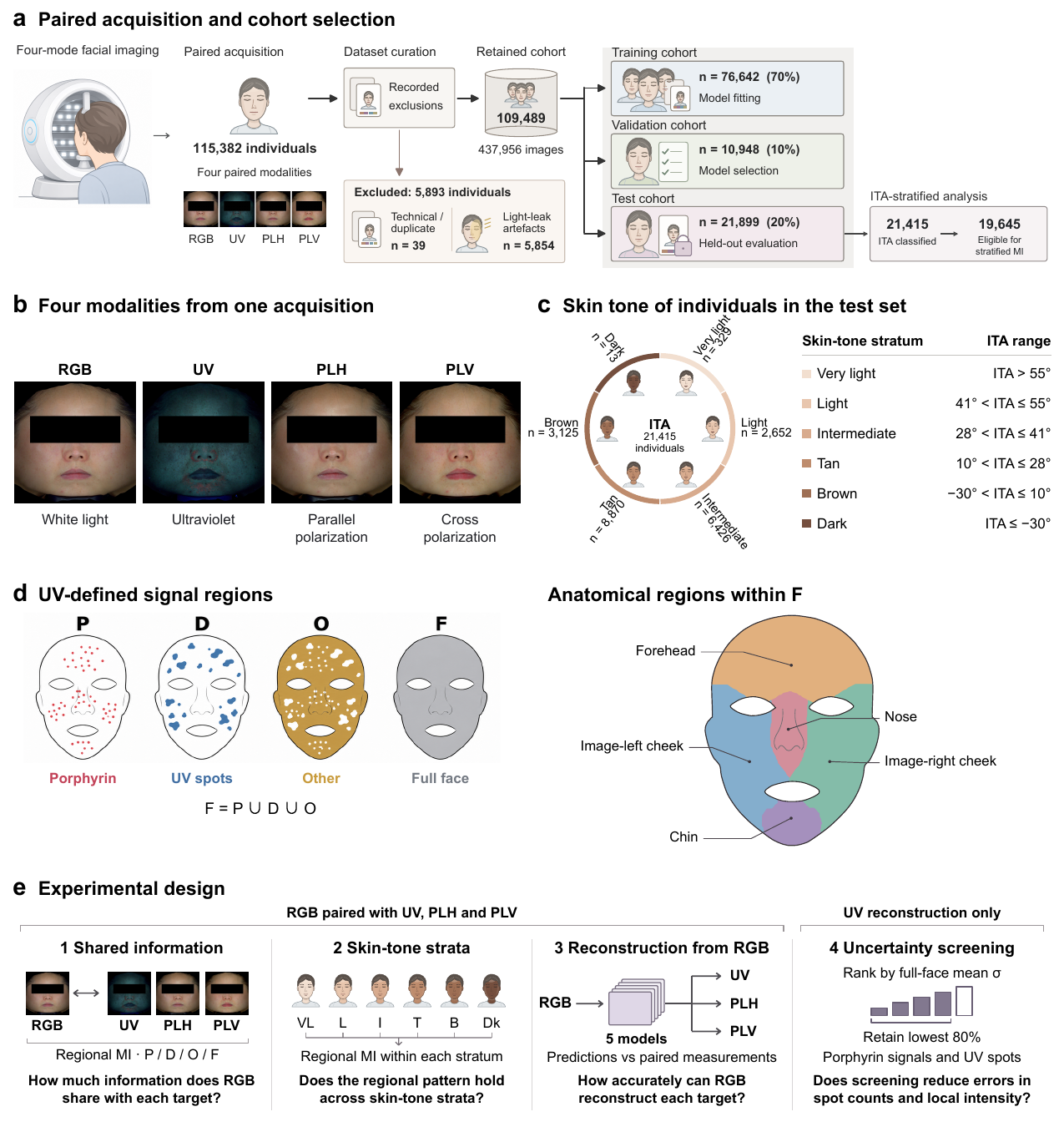}\par
\setlength{\abovecaptionskip}{4pt}
\caption{Study cohort and experimental design.
\textbf{(a)} Four-modality images were acquired from 115,382 individuals. The flowchart shows exclusions, cohort allocation, and eligibility for ITA-stratified analysis. After quality control and removal of one duplicate four-image set, 109,489 individuals remained.
\textbf{(b)} White-light RGB, UV-excited fluorescence, parallel-polarized light (PLH), and cross-polarized light (PLV) images from one capture.
\textbf{(c)} Counts and individual typology angle (ITA) thresholds for six skin-tone strata before filtering by region size.
\textbf{(d)} Measured UV defines the porphyrin-signal region ($P$), UV-spot region ($D$), and other valid skin ($O$) within the full valid facial domain ($F$), so $F=P\cup D\cup O$. The forehead, image-left cheek, image-right cheek, nose, and chin are projected from canonical facial coordinates (Section~\ref{sec:facial-domain}).
\textbf{(e)} Regional mutual information measures how much information RGB shares with each target. Repeating the analysis within ITA strata tests whether the ordering holds across skin tones. Comparing model predictions with measured images tests reconstruction at multiple scales. For UV reconstruction, we tested whether screening by mean full-face predictive uncertainty reduced errors in whole-face spot counts and local signal intensity.}
\label{fig:atlas}
\end{minipage}
\end{figure*}

Ordinary facial photography and specialized clinical skin imaging capture the same face yet interrogate distinct physical signals (Fig.~\ref{fig:atlas}a,b). White-light RGB photography records broadband visible reflectance, whereas polarized-light imaging alters the balance between surface specular reflection and subsurface scattering~\cite{anderson1991,jacques2002,wang2021skingloss,foolad2016facialredness}. Ultraviolet (UV) imaging can enhance epidermal melanin contrast and excite follicular fluorescence~\cite{ren2024}. Since specialized illumination requires dedicated hardware and controlled capture conditions, synthesizing UV-like images from standard RGB photographs is an attractive prospect for large-scale skin assessment and remote screening. How much of the biological information measured under specialized illumination is already present in an RGB photograph, and where does the available signal limit cross-modal reconstruction?

UV skin imaging brings this question into focus through two signals with distinct physical relationships to visible light. Melanin absorbs across both visible and ultraviolet wavelengths~\cite{anderson1981}, giving hyperpigmented spots and photodamage patterns in reflected UV photographs~\cite{crowther2020,gamble2012} a partial counterpart in ordinary skin colour. Follicular fluorescence arises when near-UV or violet light excites porphyrins synthesized by \textit{Cutibacterium acnes}, causing them to emit visible light~\cite{wang2012,mcginley1980}. Clinical studies have linked this signal to acne lesions and facial sebum distribution~\cite{richter2016,patwardhan2017,choi2012}. Measuring the area occupied by fluorescent material~\cite{uvsegment2025} or counting fluorescent keratotic plugs~\cite{takeuchi2026} requires resolving discrete local features in the measured image. Assessing whether an RGB photograph contains enough information to substitute for measured UV therefore requires separate evaluation of pigmentation and fluorescence.

Prior work on facial RGB-to-UV synthesis has shown that deep networks can translate an ordinary photograph into a visually convincing UV-like image. Early studies evaluated whole-image similarity. Matsuo and Hasegawa compared a U-Net and a convolutional autoencoder~\cite{matsuo2020} using peak signal-to-noise ratio (PSNR). Subsequent studies introduced patch-blended generative and convolutional models~\cite{jiang2022,margalef2023}, and Ma et al.\ evaluated paired adversarial synthesis~\cite{isola2017,ma2023rgbuv} using both PSNR and the structural similarity index (SSIM). For pigmentation, UV-photo Net showed across paired photographs from 184 participants that the fraction of cheek area occupied by pigmentary spots in generated images correlated with the measured fraction~\cite{kojima2021}. Related work on age spots~\cite{matsuo2021} extended synthesis to smartphone photographs~\cite{matsuo2022}. Approaches included translating smartphone photographs into the clinical RGB domain using cycle consistency~\cite{zhu2017} before applying paired RGB-to-UV synthesis~\cite{hasegawa2023}, and using aligned smartphone and clinical images to reconstruct individual facial regions~\cite{kuramoto2023}.

These studies show that reconstructed images can preserve overall appearance and support pigment-area assessment. Follicular fluorescence poses a finer spatial problem. Watanabe and Hasegawa trained deep networks to predict porphyrin fluorescence from visible-light images~\cite{watanabe2023,watanabe2024}, and a related patent application reported pixel-value correlations between predicted and measured fluorescence~\cite{watanabe_patent2024}. In the journal study, the authors scored each validation crop by summing the positive differences between its red- and green-channel intensities. Predicted and measured crop scores correlated at $r=0.833$, although some predicted fluorescent foci appeared at different locations from their measured counterparts~\cite{watanabe2024}. Global facial shading and aggregate regional scores can thus agree even when individual foci are missed, spuriously generated, or displaced. Distinguishing plausible image appearance from accurate local signal recovery~\cite{blau2018,cohen2018} is central to defining the limits of RGB skin imaging, particularly when follicular assessment depends on counting, quantifying, or locating individual fluorescent foci.

Spectral reconstruction theory provides a physical basis for this signal-dependent limit. Distinct reflectance spectra can yield identical three-channel RGB values, making recovery of higher-dimensional spectral properties from an RGB photograph an ill-posed inverse problem~\cite{arad2016,lin2020}. This problem has been studied in natural-scene spectral benchmarks~\cite{chakrabarti2011,arad2022}. In skin optics, Hyper-Skin evaluated spectral recovery from synthetic RGB images using data from 51 participants~\cite{ng2023}. Visible colour has also been used to separate melanin and haemoglobin contributions~\cite{tsumura1999} and to synthesize cross-polarized images for pigment mapping~\cite{crosspol2024}. How much information RGB shares with different clinical imaging modalities and with individual biological signals remains to be systematically characterized. Ordinary and polarized photographs both record visible reflectance, and pigmentation contributes contrast under both visible and UV illumination. Follicular fluorescence depends on a separate excitation-and-emission process~\cite{patwardhan2017}. These optical mechanisms predict the greatest shared information between RGB and polarized-light images, an intermediate association with UV pigmentation, and the weakest association with porphyrin fluorescence.

To test this optical prediction at population scale, we constructed the Skin Image Information Boundary Atlas (SIIBA) using paired RGB, UV, parallel-polarized light (PLH), and cross-polarized light (PLV) images from 109,489 individuals (Fig.~\ref{fig:atlas}). Using measured UV images, we partitioned the full valid face ($F$) into porphyrin-signal regions ($P$), UV-spot regions ($D$), and other valid skin ($O$). We estimated pixel-level mutual information~\cite{kraskov2004} at corresponding skin locations to quantify how much information RGB shared with each target. We then tested whether the regional ordering held across estimator settings, spatial resolutions, and skin-tone strata defined by individual typology angle (ITA)~\cite{delbino2006,chardon1991}.

Pixel-level mutual information measures colour dependence at the same location. A reconstruction model can also use the surrounding facial structure. We therefore asked whether stronger RGB coupling with polarized light translated into lower reconstruction error, and whether facial context could compensate for weak local RGB--UV dependence in porphyrin regions. To test whether these patterns held across architectures, we compared paired measurements with reconstructions from five models: Single-target U-Net, Multi-target U-Net, U-Net++, Swin Transformer, and a latent diffusion model (LDM)~\cite{ronneberger2015,zhou2018,liu2021,rombach2022,song2021,salimans2022}.

We next asked which skin measurements these reconstructions could support. For all three target modalities, we compared reconstructed and measured mean intensities in facial regions such as the forehead and cheeks. For UV, we also assessed spot counts, area fractions, contrast burden, and individual spot locations for both porphyrin signals and UV spots. Blur and translation controls tested whether smoothing or minor misalignment could explain regional differences in error. At an acne follow-up visit documented only by a standard facial photograph, a researcher can obtain a fluorescent spot count from the reconstruction but has no UV image from that visit against which to check it. We therefore used the paired images to test whether reconstructions with lower mean full-face predictive uncertainty had smaller count errors on average and whether local intensity measurements were also more accurate in those same images.

Pixel-level mutual information with RGB was higher for both polarized-light modalities than for UV, and all five models had lower full-face reconstruction errors for PLH and PLV than for UV. Within UV images, mutual information was lowest in porphyrin regions, intermediate in UV-spot regions, and highest in the remaining valid skin. Mean UV intensity was well preserved in selected facial regions, but this agreement did not extend to porphyrin counts, fluorescence burden, or individual spot locations. Reconstructions with lower full-face uncertainty had smaller average count errors for both spot types. In those same images, local intensity error fell in UV-spot regions and rose slightly in porphyrin regions. The measurements that an RGB reconstruction can support therefore depend on the target signal and the scale of measurement. For follicular porphyrin fluorescence, predictive uncertainty can help identify groups of reconstructions with lower average count error. Reliable spot counts, quantification of fluorescence burden, and localization of individual spots still require direct UV imaging.
\section{Results}\label{sec:results}
\subsection{Cohort and atlas construction}

We initially acquired one set of four facial images (RGB, UV, PLH, and PLV) from each of 115,382 individuals, yielding 461,528 images. Initial quality control excluded 38 image sets with black target images or nearly uniform target pixel intensities and one complete four-image set that exactly duplicated another, leaving 115,343 individuals. A further 5,854 image sets were excluded because of instrument light leakage (Supplementary Table~\ref{S-tab:supp-flow}). The curated cohort therefore comprised 109,489 individuals, each represented by one set of four images acquired in the same session. A deterministic 7:1:2 split assigned 76,642 individuals to training, 10,948 to validation, and 21,899 to held-out testing (Fig.~\ref{fig:atlas}a,b).

Within the full valid facial domain $F$, the measured UV image defines three mutually exclusive regions. The porphyrin-signal region $P$ contains detected follicular fluorescence, the UV-spot region $D$ contains detected UV spots, and $O$ comprises the other valid skin, so $F=P\cup D\cup O$ (Fig.~\ref{fig:atlas}d). Applying these masks to matched modalities compares shared information at the same facial coordinates. Anatomical regions defined in canonical facial coordinates were projected onto each face and intersected with $F$ to delineate the forehead, image-left cheek, image-right cheek, nose, and chin (Section~\ref{sec:facial-domain}). We used those anatomical regions to evaluate agreement in regional mean intensities.

Each downstream evaluation draws from the held-out test set according to its geometric or pixel-support requirements (Fig.~\ref{fig:atlas}a,c; Supplementary Table~\ref{S-tab:supp-flow}). The principal mutual-information (MI) analysis included 19,651 eligible test captures, the common-resolution cohort used 1,000, and the ITA-stratified analysis included 19,645. Reconstruction agreement, object quantification, localization, and perturbation controls began from the 21,422 captures with usable facial geometry.

\subsection{Shared information follows an optical hierarchy}

\begin{figure*}[p]
\ifdefined\RawFloats\RawFloats\fi
\begin{minipage}[t][\dimexpr\textheight-2pt\relax][t]{\textwidth}
\centering
\includegraphics[width=\linewidth]{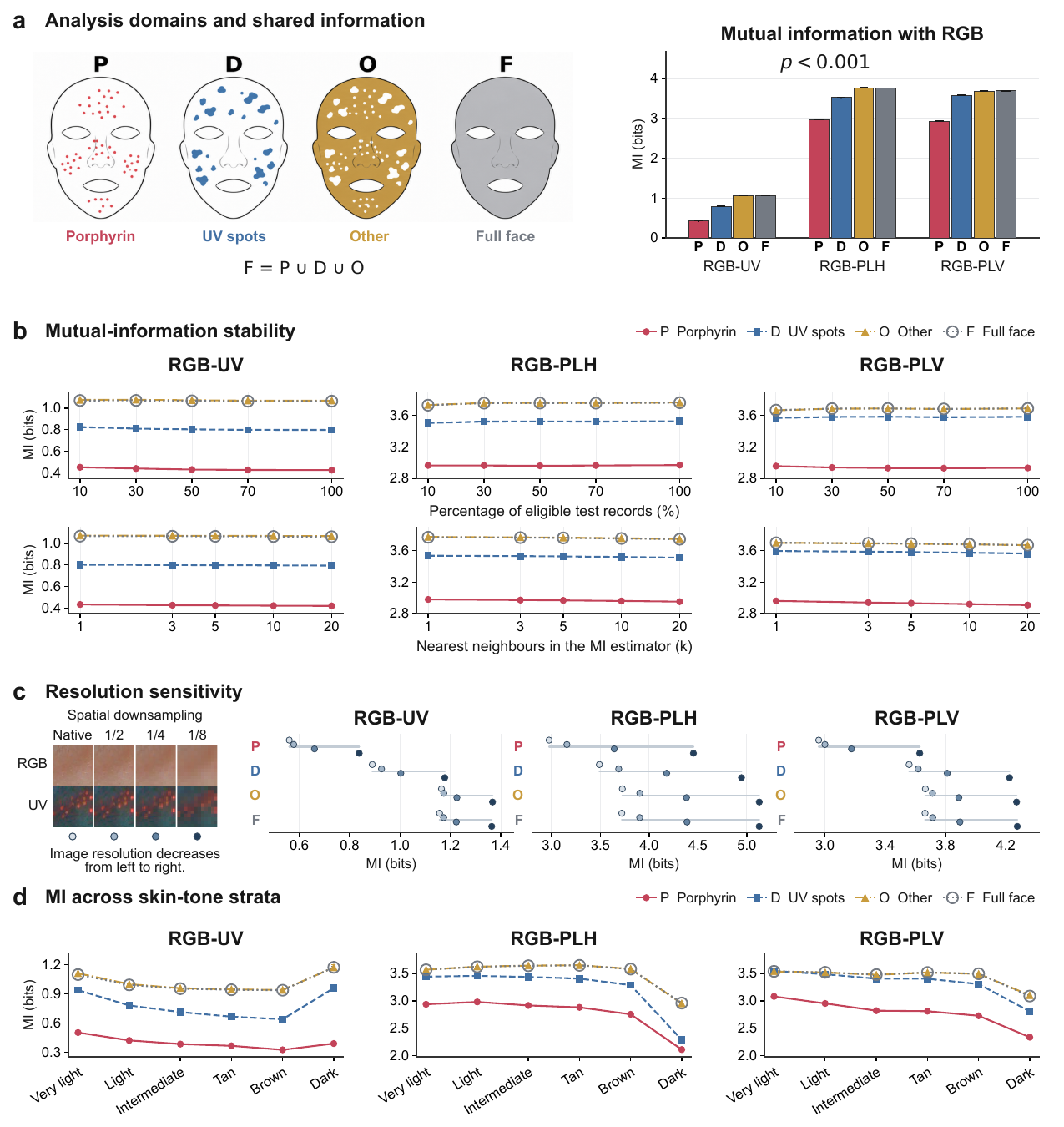}\par
\setlength{\abovecaptionskip}{4pt}
\caption{Regional mutual information (MI) between RGB and three target modalities.
\textbf{(a)} The schematic defines the full valid facial domain ($F$), its porphyrin-signal region ($P$), UV-spot region ($D$), and other valid skin ($O$). The bars compare RGB--UV, RGB--PLH, and RGB--PLV MI across all four domains. Full-face MI was higher for RGB--PLH than for RGB--UV (two-sided exact sign test on within-capture MI differences, $p < 0.001$).
\textbf{(b)} Sensitivity of MI to the share of eligible test captures and the number of nearest neighbours.
\textbf{(c)} Matched RGB and UV crops illustrate downsampling from native resolution at left to the coarsest grid at right. Fractions give image width and height relative to the native images. The plots show MI at the corresponding scales.
\textbf{(d)} Regional MI across skin-tone strata. Error bars show one SD across three pixel resamplings.}
\label{fig:mi}
\end{minipage}
\end{figure*}

We first studied whether the physical distinction among white-light, polarized, and UV-excited modalities corresponds to an optical hierarchy of shared information with RGB. Evaluating pixel-level mutual information across the 19,651 eligible test captures (1,000 sampled points per capture and region), RGB shared 2.9678--3.7662 bits with PLH and 2.9319--3.6902 bits with PLV across $P$, $D$, $O$, and $F$ (Fig.~\ref{fig:mi}a and Supplementary Table~\ref{S-supp:main-1a}). For UV, mutual information was significantly lower across the facial partition, with $0.4257\pm0.0004$ bits in the porphyrin-signal region ($P$), $0.7979\pm0.0003$ bits in the UV-spot region ($D$), and $1.0699\pm0.0003$ bits in other valid skin ($O$). In the paired sign test reported in Fig.~\ref{fig:mi}a, full-face MI was significantly lower for RGB--UV than for RGB--PLH. Values after $\pm$ denote sample standard deviations across three pixel resamplings.

Comparing the polarized modalities against UV clarifies why porphyrin regions sit at the bottom of this optical hierarchy. Since $P$ is defined on measured UV, those locations can differ from surrounding skin in surface texture and geometry as well as fluorescence, and RGB--PLH and RGB--PLV mutual information were modestly lower in $P$ than in $O$ (2.9678 versus 3.7662 bits for PLH, and 2.9319 versus 3.6888 bits for PLV). For RGB--UV, however, the proportional drop was far steeper, falling from 1.0699 bits in $O$ to 0.4257 bits in $P$. Porphyrin regions thus exhibit a pronounced loss of cross-modal dependence specific to the fluorescence channel, consistent with UV-excited emission carrying information largely absent under white light.

This $P<D<O$ ordering was insensitive to estimator settings and sample size. Raising the sampling budget from 100 to 1,000 pixels per capture shifted RGB--UV mutual information in $P$ only slightly, from $0.4186\pm0.0005$ to $0.4257\pm0.0004$ bits. Similarly, varying the nearest-neighbour count from $k=1$ to $k=20$ moved the estimate from $0.4342\pm0.0007$ to $0.4211\pm0.0004$ bits, and expanding the cohort fraction from 10\% to 100\% shifted it from $0.4521\pm0.0002$ to $0.4257\pm0.0004$ bits (Fig.~\ref{fig:mi}b and Supplementary Table~\ref{S-tab:rev-mi-sensitivity}). Across every tested setting, these estimator shifts remained negligible compared with the separation between $P$, $D$, and $O$, and between UV and polarized light.

\subsection{The optical hierarchy persists across spatial image resolutions and skin tones}

Smartphone RGB photographs may be resized before upload or analysis, and small follicular fluorescent spots may occupy only a few pixels. To test whether reducing image resolution altered the optical hierarchy, we compared mutual information in the same 1,000 eligible individuals from the test set (see Section~3.5 for selection details) at native resolution and after reducing both image width and height to $1/2$, $1/4$, or $1/8$ of their original values. At each scale, we redetected the porphyrin-signal regions ($P$) and UV-spot regions ($D$) on the measured UV images and sampled 1,000 pixels per region for each individual to estimate mutual information (MI) for all six modality pairs (RGB--UV, RGB--PLH, RGB--PLV, UV--PLH, UV--PLV, and PLH--PLV; Fig.~\ref{fig:mi}c and Supplementary Table~\ref{S-tab:s1c}). MI increased after downsampling for all six pairs, consistent with local smoothing reducing differences between neighbouring pixels. For example, when image width and height were reduced to $1/8$ of their original values, RGB--UV MI rose from 0.560 to 0.838 bits in $P$, from 0.890 to 1.178 bits in $D$, and from 1.165 to 1.368 bits in the remaining valid skin ($O$). Despite these changes in absolute MI, the optical hierarchy held at all four resolutions. RGB shared more information with either polarized modality than with UV, and RGB--UV MI was consistently lowest in $P$, intermediate in $D$, and highest in $O$.

Finally, we stratified the test set by individual typology angle (ITA) to test whether the optical hierarchy varied with skin tone. Of the 21,899 individuals in the test set, 19,645 met both the ITA and minimum regional pixel-count criteria. Of the remaining 2,254 individuals, 484 could not be assigned to an ITA stratum and 1,770 had insufficient regional pixel counts. Absolute RGB--UV MI declined from the Very light to the Brown stratum. For example, MI in $P$, $D$, and $O$ was 0.501, 0.939, and 1.113 bits, respectively, in the Very light stratum and 0.323, 0.638, and 0.941 bits in the Brown stratum. The $P<D<O$ ordering held within every skin-tone stratum (Fig.~\ref{fig:mi}d and Supplementary Table~\ref{S-tab:rev-ita}). Across estimator settings, image resolutions, and skin-tone strata, the porphyrin-signal region consistently shared the least information with RGB.

\begin{figure*}[p]
\ifdefined\RawFloats\RawFloats\fi
\begin{minipage}[t][\dimexpr\textheight-2pt\relax][t]{\textwidth}
\centering
\includegraphics[page=1,width=\linewidth]{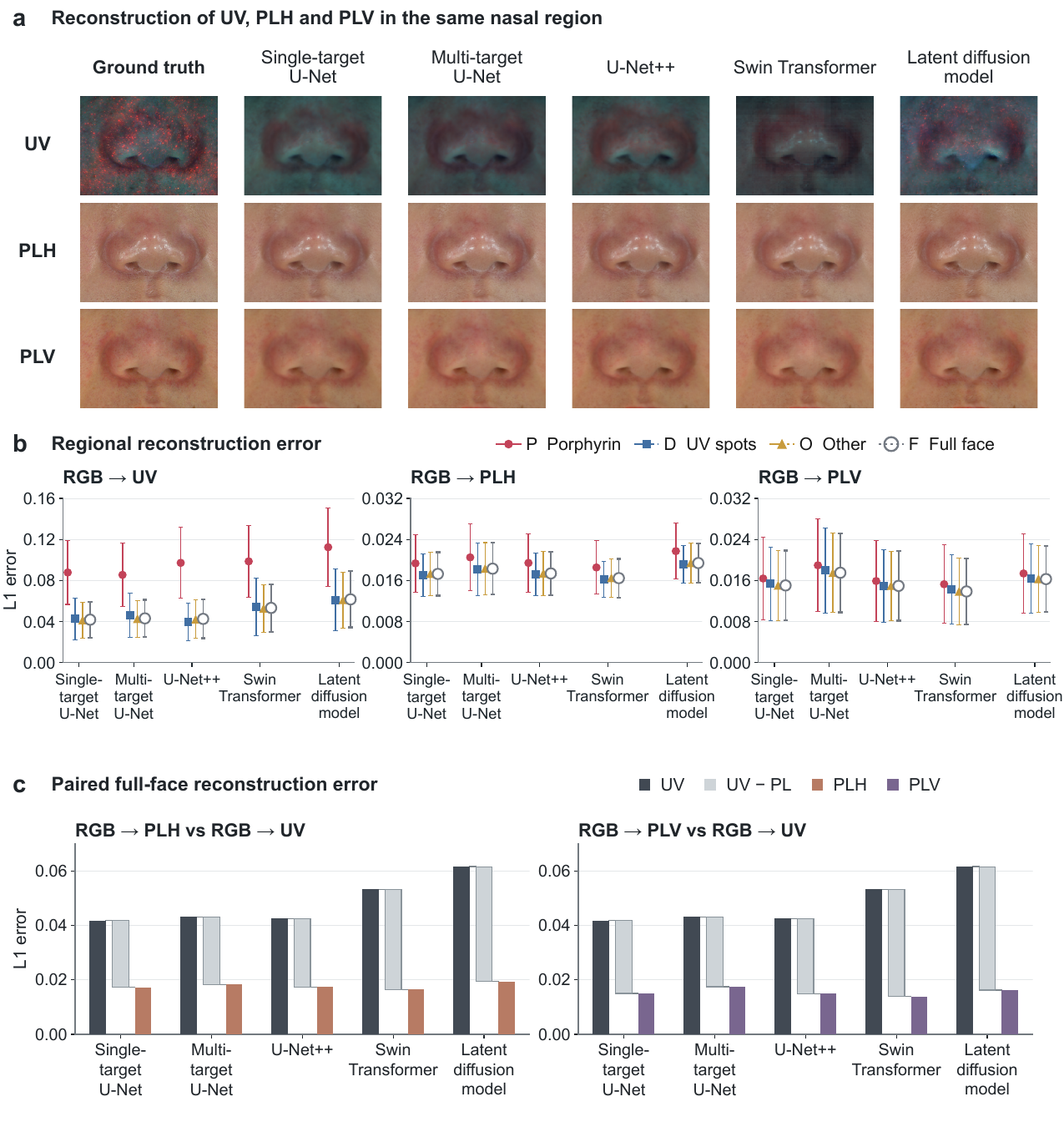}\par
\setlength{\abovecaptionskip}{4pt}
\caption{Reconstruction of UV and polarized images from RGB across measurement scales.
\textbf{(a)} Measured and reconstructed images of the same nasal region in one individual from the held-out test set. From top to bottom, the rows show UV-excited fluorescence (UV), parallel-polarized light (PLH), and cross-polarized light (PLV). From left to right, the columns show the measured image (Ground truth) followed by reconstructions from the same RGB input by Single-target U-Net, Multi-target U-Net, U-Net++, Swin Transformer, and the latent diffusion model (LDM).
\textbf{(b)} Points show the mean absolute error (L1) between reconstructed and measured images in the porphyrin-signal region ($P$), UV-spot region ($D$), other valid skin ($O$), and full valid face ($F$). Error bars show one standard deviation across captures.
\textbf{(c)} Full-face L1 for UV is compared with PLH (left) and PLV (right) for each model. Grey segments show the mean paired difference, calculated by subtracting the polarized-target L1 from the UV L1 within each capture.}
\label{fig:reconstruction}
\end{minipage}
\end{figure*}

\begin{figure*}[p]
\ifdefined\RawFloats\RawFloats\fi
\begin{minipage}[t][\dimexpr\textheight-2pt\relax][t]{\textwidth}
\centering
\includegraphics[page=2,width=\linewidth]{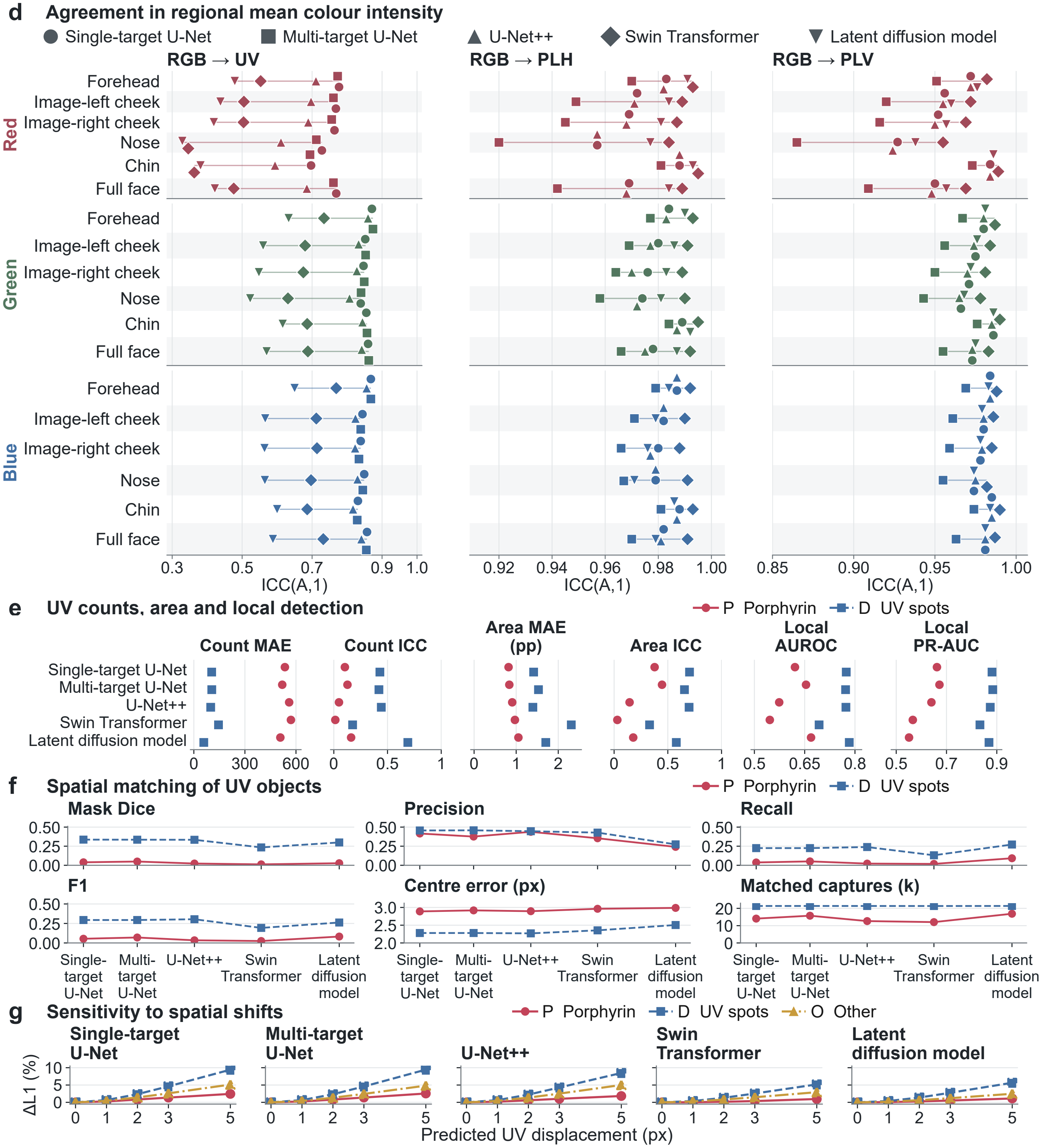}\par
\setlength{\abovecaptionskip}{4pt}
\addtocounter{figure}{-1}
\ifdefined\theHfigure\renewcommand{\theHfigure}{reconstruction.continued}\fi
\caption[]{Reconstruction of UV and polarized images from RGB across measurement scales (continued).
\textbf{(d)} For UV and each polarized target, the absolute-agreement intraclass correlation coefficient, ICC(A,1), measures agreement between reconstructed and measured regional mean intensities in the red, green and blue channels (Supplementary Table~\ref{S-supp:main-3b}). Values closer to 1 indicate stronger agreement. Symbols identify models. Each horizontal line connects the lowest and highest model estimates for a given region and channel.
\textbf{(e)} Count mean absolute error (MAE) is the absolute difference between predicted and measured object counts per capture, averaged across captures. Area MAE is the mean absolute difference between predicted and measured signal area fractions, expressed in percentage points of valid facial area. Count ICC and area ICC measure absolute agreement in counts and area fractions across captures. Local AUROC and PR-AUC assess detection of measured signals in $64 \times 64$-pixel windows using the predicted area fraction as the score.
\textbf{(f)} Mask Dice measures overlap between predicted and measured signal masks. Precision, recall and F1 summarize object matching at a 5-pixel centroid-distance tolerance. Centre error is the distance between matched centroids. Matched captures are those with at least one matched object, reported in thousands.
\textbf{(g)} Curves show the percentage change in L1 error relative to zero shift when the predicted UV image is shifted without additional blurring.}
\end{minipage}
\end{figure*}

\subsection{Reconstruction quality varies by target modality and signal region}

Pixel-level mutual information measures colour dependence at corresponding locations, whereas reconstruction models can also exploit surrounding facial structure. To test whether spatial context overcomes local information limits across modalities and facial regions, we evaluated five deep learning models with architectures spanning convolutional, transformer, and latent-diffusion families (ranging from 7,763,140 parameters in Single-target U-Net to more than 22,800,000 parameters in LDM). Figure~\ref{fig:reconstruction}a shows the same nasal region from one held-out capture, comparing the measured UV, PLH, and PLV images with the corresponding reconstructions from all five models given the same RGB input.

Using the same masks derived from measured UV, we found that porphyrin-region pixels that were difficult to reconstruct in UV were easier to reconstruct in polarized light. For Single-target U-Net, mean L1 in $P$ was 0.088 for UV, compared with 0.019 for PLH and 0.016 for PLV. Across $P$, $D$, $O$, and $F$, all five models had lower mean L1 for both polarized targets than for UV (Fig.~\ref{fig:reconstruction}b and Supplementary Table~\ref{S-tab:rev-reconstruction}). Paired full-face comparisons across 21,422 test captures confirmed this pattern: across all ten model--modality comparisons (five models, each evaluated against PLH and PLV), the 95\% bootstrap confidence interval for the mean paired difference in L1 (UV minus the corresponding polarized target) lay entirely above zero (Fig.~\ref{fig:reconstruction}c and Supplementary Table~\ref{S-supp:main-3a}).

For UV reconstruction, all five models reproduced the same regional error ordering, $P \gg D \approx O$, indicating that the porphyrin deficit persists regardless of model family or capacity (Fig.~\ref{fig:reconstruction}b and Supplementary Table~\ref{S-tab:s3a}). Mean L1 in $P$ ranged from 0.086 to 0.112 across models, approximately twice the errors observed in $D$ and $O$. For Single-target U-Net, L1 was $0.088 \pm 0.031$ in $P$, compared with $0.043 \pm 0.020$ in $D$ and $0.041 \pm 0.018$ in $O$. Peak signal-to-noise ratio (PSNR) and structural similarity (SSIM) showed the same separation: for Single-target U-Net, PSNR fell from $26.17 \pm 2.92$~dB in $D$ to $18.33 \pm 2.77$~dB in $P$, and SSIM fell from $0.699 \pm 0.041$ to $0.516 \pm 0.077$. Although overall pixel accuracy varied across Single-target U-Net, Multi-target U-Net, U-Net++, Swin, and LDM, reconstruction quality was consistently lower in $P$ than in the other two regions, while $D$ and $O$ showed similar fidelity.

\subsection{Regional intensity agreement and the limits of porphyrin recovery}

Large pixel errors at small fluorescent foci can have little effect on measurements averaged over a larger region of the same image. If a reconstruction captures the overall skin reflectance and shading within a facial region, spatial averaging can reduce the influence of missed or displaced spots. To examine this dependence on measurement scale, we extended the analysis from the signal-defined regions ($P$, $D$, and $O$) to five anatomical regions (forehead, image-left cheek, image-right cheek, nose, and chin) and the full valid face. Across 21,422 captures with usable facial geometry, we assessed agreement between reconstructed and measured regional mean intensities using the absolute-agreement intraclass correlation coefficient, ICC(A,1) (Fig.~\ref{fig:reconstruction}d and Supplementary Table~\ref{S-tab:rev-intensity}).

Across the five anatomical regions (forehead, image-left cheek, image-right cheek, nose, and chin), agreement between reconstructed and measured mean intensities was higher for both polarized-light targets than for UV. For Single-target U-Net, ICC(A,1) across regions and colour channels ranged from 0.957 to 0.989 for PLH, from 0.927 to 0.986 for PLV, and from 0.697 to 0.871 for UV. In the forehead green channel, UV ICC(A,1) was 0.871 for Single-target U-Net and 0.874 for Multi-target U-Net (Supplementary Table~\ref{S-supp:main-3b}). For mean blue-channel intensity in the forehead, ICC(A,1) was 0.987 for PLH, 0.984 for PLV, and 0.868 for UV (Fig.~\ref{fig:reconstruction}d and Supplementary Table~\ref{S-supp:main-3b}). For UV reconstruction, forehead blue-channel ICC(A,1) ranged from 0.856 to 0.868 across the three U-Net models, compared with 0.769 for Swin Transformer and 0.650 for the LDM. Across the three U-Net models, ICC(A,1) for full-face green- and blue-channel mean intensities ranged from 0.841 to 0.862. Agreement was lower in the red channel, where reddish-orange porphyrin fluorescence is most prominent. For Single-target U-Net, forehead ICC(A,1) was 0.777 in the red channel, compared with 0.868 in the blue channel (Supplementary Table~\ref{S-tab:rev-intensity}).

Averaging over an anatomical region such as the forehead or cheek pools the intensities of small fluorescent spots with those of many surrounding skin pixels and discards information about spot location. A reconstruction can therefore match the measured mean brightness even when individual fluorescent spots are missed or displaced. For studies that use follicular fluorescence as a marker, two further measurements matter: how many spots are present across the face and whether they appear at their measured locations. We assessed both by applying the same detector to measured and reconstructed UV images across the full valid face.

Measured UV images contained a mean of 584.964 detected porphyrin spots per capture. The four deterministic models predicted means of only 18.186--75.148 spots per capture, with count ICC(A,1) values of 0.014--0.127 (Fig.~\ref{fig:reconstruction}e and Supplementary Table~\ref{S-tab:s3cf-p}). LDM generated more candidate spots, averaging 198.143 per capture, but count agreement remained low at 0.161. Agreement was higher for UV-spot counts, with ICC(A,1) values of 0.420--0.442 across the three U-Net models and 0.689 for LDM (Supplementary Table~\ref{S-tab:s3cf-d}).

Count, area fraction, and contrast burden capture different properties of the signal. Count measures the number of discrete spots, area fraction measures the proportion of valid skin they occupy, and contrast burden weights their extent by signal contrast. For porphyrin fluorescence, contrast was defined as the positive excess of red-channel intensity over the mean of the green and blue channels. Single-target U-Net and Multi-target U-Net showed moderate agreement for porphyrin area fraction, with ICC(A,1) values of 0.377 and 0.446, respectively. For contrast burden, the corresponding values fell to 0.073 and 0.062, with a range of 0.002--0.073 across all five models. Thus, a reconstruction could approximate the area occupied by fluorescence even when it poorly reproduced the intensity of that fluorescence. For UV spots, agreement was higher for both area fraction and contrast burden, with ICC(A,1) reaching 0.702 and 0.622, respectively.

The difference between the two signals persisted when the task was to detect whether a signal was present anywhere within a local window. In $64\times64$-pixel windows, the area under the receiver operating characteristic curve (AUROC) ranged from 0.546 to 0.669 for porphyrin detection and from 0.693 to 0.783 for UV-spot detection. Enlarging the window to $128\times128$ pixels improved detection for both signals. AUROC ranged from 0.571 to 0.701 for porphyrin spots and from 0.759 to 0.831 for UV spots, with lower porphyrin detection performance across models (Supplementary Table~\ref{S-tab:uv-local-detection}).

When individual predicted spots had to match measured spots in position, localization was particularly limited for porphyrin fluorescence. At a 5-pixel centroid-distance tolerance, mean recall across the five models ranged from 0.018 to 0.092 for porphyrin spots and from 0.131 to 0.272 for UV spots (Fig.~\ref{fig:reconstruction}f and Supplementary Table~\ref{S-tab:uv-localization}). Recall was defined only for captures with at least one corresponding spot detected in the measured image on the $1024\times1024$ model grid. Of the 21,422 captures with usable facial geometry, 947 had no detected porphyrin spot and three had no detected UV spot in the measured image, leaving 20,475 and 21,419 captures for the respective recall estimates. Precision was also undefined for captures with no predicted porphyrin spots, which affected 2,946--5,918 captures per deterministic model (Supplementary Table~\ref{S-tab:s3dna-p-5}). Although LDM generated nearly four times as many candidate spots as Single-target U-Net, its recall at 5 pixels remained below 10\%.

To assess how much spatial correspondence exceeded chance overlap, we used a conditional random-centre control that preserved each model's predicted spot count within each anatomical region while randomizing spot locations. At centroid-distance tolerances of 2, 5, and 10 pixels, porphyrin recall for Single-target U-Net was 0.010, 0.037, and 0.065, respectively, compared with 0.002, 0.011, and 0.022 under random placement. At 5 pixels, LDM achieved a recall of 0.092, compared with 0.032 for its random control. Although the predictions outperformed random placement, each of the five models recovered fewer than one in ten measured porphyrin spots within 5 pixels of its observed location. Recovering the locations of individual porphyrin spots was the clearest limit of RGB-based synthesis in this study.

\subsection{Sensitivity of RGB-to-UV reconstruction to spatial misalignment and blur}

Since porphyrin puncta typically span only a few pixels, slight misalignment between RGB and UV images could inflate reconstruction errors in porphyrin regions. We tested this possibility on a common evaluation domain excluding a 26-pixel outer border (leaving 21,379 captures with nonempty $P$ support, 21,418 with nonempty $D$ support, and 21,422 in $O$ and $F$) by applying translations of varying magnitude and Gaussian blur at multiple scales to the predicted UV images. Without perturbation, L1, PSNR, and SSIM matched the main reconstruction benchmark at the reported precision (Fig.~\ref{fig:reconstruction}b, Supplementary Table~\ref{S-tab:s3a}, and Supplementary Section~\ref{S-sec:supp-alignment}). Across the tested shifts and blur scales, reconstruction quality remained lower in $P$ than in $D$ or $O$, while $D$ and $O$ showed similar fidelity (Fig.~\ref{fig:reconstruction}g for spatial shifts; Supplementary Section~\ref{S-sec:supp-alignment} for the full analysis). For Single-target U-Net without added blur, a 5-pixel shift increased L1 error only slightly, from $0.088\pm0.031$ to $0.090\pm0.031$ in $P$, from $0.043\pm0.020$ to $0.047\pm0.021$ in $D$, and from $0.041\pm0.018$ to $0.043\pm0.017$ in $O$.

Conversely, selecting the best rigid translation for each capture did not narrow the regional error gap. We evaluated 121 integer translations within $\pm5$ pixels along each axis, selected the offset that minimized full-face L1 error, and applied the same offset uniformly to $P$, $D$, and $O$. After correction, porphyrin-region L1 error was unchanged to three decimal places for all four deterministic models and changed from $0.112\pm0.038$ to $0.113\pm0.039$ for LDM (Supplementary Table~\ref{S-tab:supp-alignment}). Small rigid offsets within the tested range were therefore insufficient to explain the higher reconstruction error in porphyrin regions.

\subsection{The value of uncertainty-based screening varies with the clinical imaging task and UV signal type}
\label{sec:uncertainty-results}

\begin{figure*}[!tp]
\centering
\includegraphics[width=\textwidth]{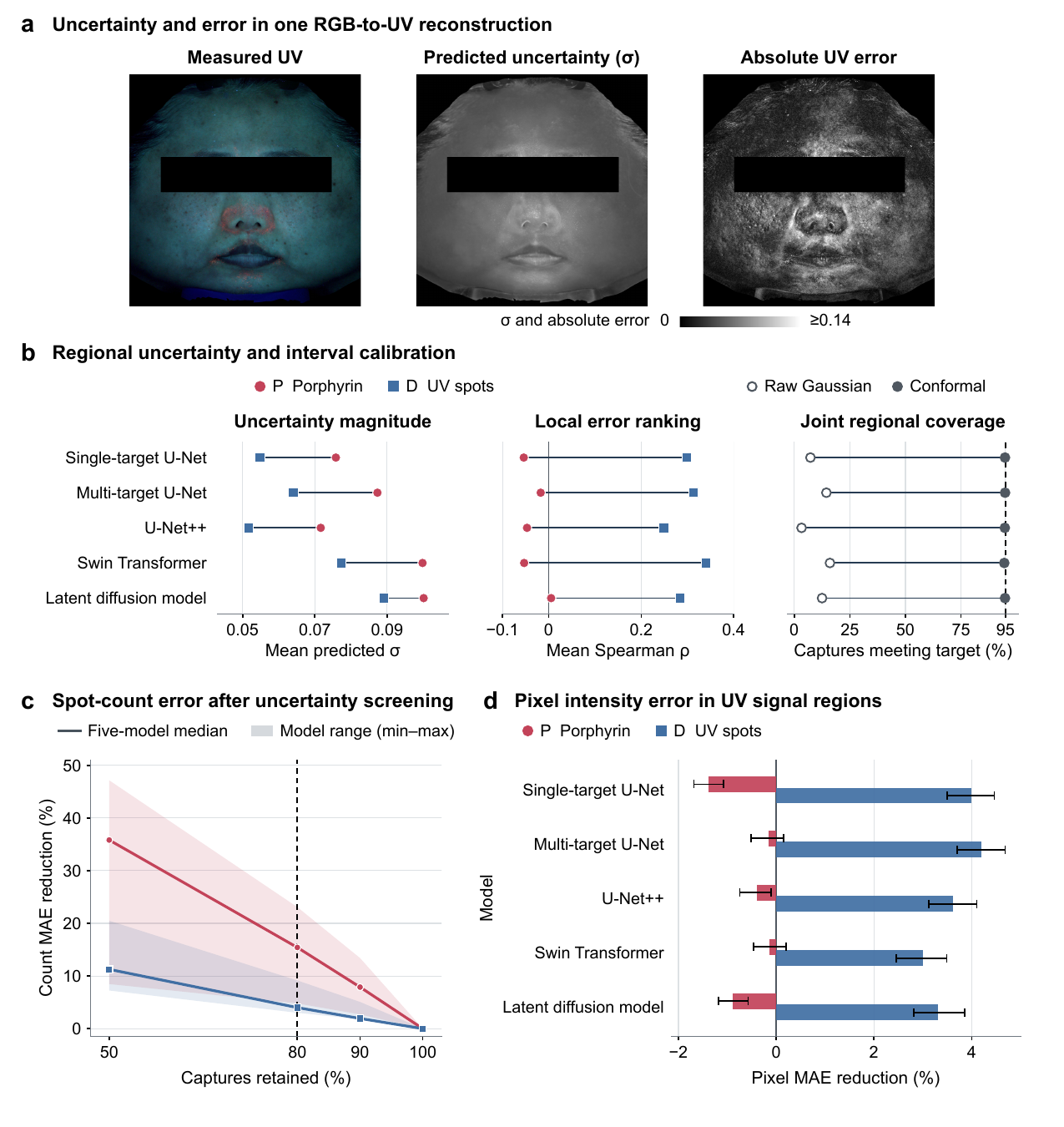}
\caption{The benefit of uncertainty screening varies by UV signal and measurement task.
\textbf{(a)} Measured UV image, predicted uncertainty ($\sigma$), and absolute reconstruction error for the same face.
\textbf{(b)} Left, mean predicted $\sigma$ in the porphyrin ($P$) and UV-spot ($D$) regions. Centre, Spearman correlation between $\sigma$ and channel-averaged absolute pixel error, calculated within each region of each capture and then averaged across captures. Right, percentage of captures meeting the joint coverage criterion before calibration (open circles) and after split conformal calibration (filled circles). A capture met the criterion if the prediction intervals covered at least 95\% of measured channel intensities in every nonempty region among $P$, $D$, other valid skin ($O$), and the full valid face ($F$), with pixels weighted by their regional membership. The dashed line marks the target of 95\% of captures. In all three plots, each horizontal line connects estimates for the same model.
\textbf{(c)} Each model ranked captures by mean full-face $\sigma$ and retained those with the lowest values. Curves show the percentage reduction in whole-face spot-count mean absolute error (MAE) relative to retaining all eligible captures. The red curve with circles represents porphyrin spots, and the blue curve with squares represents UV spots. At each retention level, the curve shows the median error reduction across the five models, and the shaded band of the same colour spans their minimum and maximum reductions.
\textbf{(d)} Percentage reduction in pixel MAE within $P$ and $D$ for the same 80\% of captures retained by each model. Positive values indicate lower error relative to all eligible captures. Error bars show paired 95\% bootstrap confidence intervals.}
\label{fig:uncertainty}
\end{figure*}

Whether uncertainty-based screening identifies UV reconstructions with lower measurement error depends on the task (Supplementary Tables~\ref{S-tab:uncertainty-screening} and~\ref{S-tab:uncertainty-secondary}). For porphyrin fluorescence, counting fluorescent spots across the face and measuring their local intensity place different demands on the reconstruction. Figure~\ref{fig:uncertainty}a shows the measured UV image, predicted uncertainty ($\sigma$), and absolute reconstruction error for the same capture. All five models assigned higher mean $\sigma$ to porphyrin regions than to UV-spot regions. Within individual images, the correlation between $\sigma$ and absolute pixel error was close to zero in porphyrin regions and positive in UV-spot regions across all five models. After split conformal calibration, the proportion of captures for which the prediction intervals covered at least 95\% of measured intensities in every nonempty region rose from 3.3--16.1\% to 94.5--94.8\% across models, close to the prespecified target of 95\% of captures (Fig.~\ref{fig:uncertainty}b and Supplementary Table~\ref{S-tab:uncertainty-calibration}).

To assess full-face uncertainty as a screening measure, we retained the 80\% of captures with the lowest mean full-face $\sigma$ for each model and evaluated whole-face spot counts and local intensity on the same retained images. Relative to all eligible captures, mean absolute count error fell by 4.8--23.1\% for porphyrin spots and by 3.0--9.1\% for UV spots across the five models (Fig.~\ref{fig:uncertainty}c and Supplementary Table~\ref{S-tab:uncertainty-screening}). For Single-target U-Net, the mean absolute error in porphyrin count fell from 542 to 421 spots per image. For both signals, the retained reconstructions therefore yielded more accurate whole-face counts on average.

On the same retained images, the change in local intensity error differed by signal type. Across all five models, mean absolute pixel error fell by 3.0--4.2\% in UV-spot regions and rose slightly in porphyrin regions (Fig.~\ref{fig:uncertainty}d and Supplementary Table~\ref{S-tab:uncertainty-screening}). For follicular porphyrin fluorescence, lower full-face uncertainty identified a subset of reconstructions with more accurate whole-face counts on average, but this benefit did not extend to local fluorescence intensity. For UV spots, the same screening rule identified a subset with lower average error in both whole-face counts and local intensity.

\section{Methods}\label{sec:methods}
\subsection{Paired image acquisition}
A commercial multimodal skin imaging system acquired four paired facial images in each session (Fig.~\ref{fig:atlas}a,b): white-light RGB, UV-excited fluorescence (UV), parallel-polarized light (PLH), and cross-polarized light (PLV). Native image resolution was $8000\times4000$ pixels for 104,499 individuals and $9728\times4864$ pixels for 4,977 individuals. Each of the remaining 13 individuals had a distinct native image resolution (Supplementary Table~\ref{S-tab:native-image-dimensions}).

\subsection{Capture eligibility and splitting}

Eligibility required a complete quartet of decodable JPEG images. Initial screening removed captures with black targets or targets with nearly uniform pixel intensities, along with one exact four-modality duplicate. To address instrument light leakage, an image-thumbnail classifier ranked captures by leakage probability for manual review and flagged high-confidence artefacts for batch exclusion; whenever a capture received a final light-leakage exclusion, all four paired modalities were removed together from the curated cohort (Supplementary Table~\ref{S-tab:supp-flow}; screening thresholds in Supplementary Section~\ref{S-sec:supp-qc}).

All images belonging to a capture folder were assigned jointly to training, validation, or held-out testing using deterministic salted SHA-256 hash ordering. Verification checks confirmed zero overlap in capture identifiers, directory paths, and exact image hashes between any pair of splits. 

\subsection{Image preprocessing and valid facial domain}\label{sec:facial-domain}
Information-theoretic measurements and neural reconstruction operated on distinct spatial representations suited to each task. Pixel-level mutual information was computed directly on uncropped native image grids (and their downsampled counterparts for resolution checks) to avoid interpolation distortion on fine fluorescence puncta. By contrast, all five reconstruction models took the identical centre-square crop of each paired image, resized via Lanczos resampling to $1024\times1024$ pixels and normalized to $[0,1]$, without random cropping or data augmentation during training.

The valid facial domain $F$ combined the MediaPipe facial outline \cite{kartynnik2019} with an upper-forehead extension constrained to nonblack UV pixels, excluding the eye and outer-lip regions. Five anatomical regions (forehead, nose, chin, image-left cheek, and image-right cheek) were defined in canonical facial coordinates, projected onto model pixel centres, and intersected with $F$ to support region-averaged intensity and object summaries.

\subsection{UV signal regions}
We defined $P$ on the native measured UV photograph by converting its colour channels to hue, saturation, and value (HSV). We traced the outer contours of pixels in each fluorescence colour band, suppressed nearby duplicate detections, and retained contours with a centre inside the facial mask. Within $F$, a pixel belonged to $P$ if it lay inside a retained contour and satisfied at least one colour band. For $D$, the detector compared a candidate's dark core with surrounding skin in the value channel, $V=\max(R,G,B)$, and screened out anatomical structures and red fluorescence. Here, $R$, $G$, and $B$ denote the red, green, and blue channel intensities at the same pixel, respectively. A candidate whose filled footprint overlapped $P$ or a retained porphyrin contour was excluded in full. Other valid skin comprised $O=F\setminus(P\cup D)$. The colour thresholds and local contrast criteria are given in Supplementary Section~\ref{S-sec:supp-mask-qc}.

For mutual-information and pixel-fidelity evaluations, these measured-UV masks fix identical spatial coordinates across RGB, UV, PLH, and PLV images (or between predictions and ground truth). For object-level evaluation, the same detection rules were applied independently to measured and synthesized UV images inside the common facial domain (mask-consistency checks in Supplementary Section~\ref{S-sec:supp-mask-qc}).

\subsection{Mutual-information estimation}
Mutual information quantifies pixel-level colour dependence between paired modalities at corresponding facial coordinates. For each capture and region, an observation pairs the three-channel colour vector in one modality with the three-channel vector at the same pixel in another. Pooling these paired vectors across selected captures, we estimated mutual information in bits using the KSG-1 nearest-neighbour estimator \cite{kraskov2004} with default $k=5$ neighbours under the Chebyshev metric. Deterministic dequantization jitter broke ties among 8-bit integer intensities, and negative finite-sample estimates were retained without clipping.

To assess the sensitivity of nearest-neighbour estimates to finite sampling and strong dependence \cite{gao2018,gao2015}, we varied the neighbour count and drew 100, 500, or 1,000 pixels without replacement per eligible capture and region. The smaller draws were nested in the 1,000-point sample. At each cohort fraction, the capture set remained fixed while pixel sampling was repeated three times; reported $\pm$ values therefore reflect resampling variability across pixels rather than between-subject uncertainty. For the resolution analysis, we screened the test set in a reproducible, hash-based pseudorandom order and included the first 1,000 individuals who met the pixel-count criterion. At native resolution and at each of the three downsampled resolutions, the porphyrin-signal region ($P$), UV-spot region ($D$), remaining valid skin ($O$), and full valid face ($F$) each had to contain at least 1,000 pixels. We used Lanczos interpolation to generate each downsampled image directly from the native image, scaling both width and height by $1/2$, $1/4$, or $1/8$. At each scale, we rescaled the facial geometry coordinates accordingly and redetected $P$ and $D$ on the downsampled UV image.

\subsection{Skin-tone stratification and analysis cohorts}
Captures were stratified by visible skin colour within $F$ using individual typology angle (ITA) \cite{chardon1991,delbino2006,delbino2013}. Images carrying embedded colour profiles were mapped to sRGB via relative colorimetric rendering (untagged images were treated as sRGB) and converted to CIELAB under a D65 white point and two-degree observer. Using the median lightness $L^*$ and yellow-blue coordinate $b^*$ inside $F$, we computed
\[
\mathrm{ITA}=\arctan\!\left[
\frac{\operatorname{median}(L^*)-50}{\operatorname{median}(b^*)}
\right]\frac{180}{\pi}
\]
in degrees. The six standard strata were very light ($>55^\circ$), light ($41^\circ<\mathrm{ITA}\leq55^\circ$), intermediate ($28^\circ<\mathrm{ITA}\leq41^\circ$), tan ($10^\circ<\mathrm{ITA}\leq28^\circ$), brown ($-30^\circ<\mathrm{ITA}\leq10^\circ$), and dark ($\mathrm{ITA}\leq-30^\circ$).

Valid ITA classification required at least 256 native pixels in $F$, at most 10\% channel clipping at zero or 255, and median $b^*>1$; stratified MI further required at least 1,000 native pixels in each of $P$, $D$, $O$, and $F$. Of the 21,899 clean test captures, 19,645 met all criteria, while 2,254 were excluded (484 unclassified and 1,770 failing minimum region size). The unstratified principal MI analysis included 19,651 eligible test captures.

Geometry-dependent evaluations (regional agreement, object quantification, localization, and alignment controls) began from 21,422 captures after excluding 286 captures with invalid landmark polygons and 191 lacking a unique detected face. Endpoint denominators depended on the available support. At zero perturbation, alignment L1 excluded 43 captures with empty $P$ support and four with empty $D$ support (leaving 21,379 in $P$, 21,418 in $D$, and 21,422 in $O$ and $F$), whereas object recall required at least one redetected measured object on the model grid.

\subsection{Reconstruction model architectures and training}

We evaluated five models for reconstructing UV, PLH, and PLV images from RGB. Single-target U-Net, U-Net++, Swin Transformer, and the LDM were trained separately for each target modality, whereas Multi-target U-Net jointly predicted all three modalities through separate output heads. Models were trained from scratch on the clean training split, and checkpoints were selected using validation performance alone. Single-target U-Net (7,763,140 parameters), Multi-target U-Net (16,909,738 parameters), and U-Net++ (9,045,924 parameters) used convolutional encoder--decoder backbones, with U-Net++ incorporating nested dense skip pathways~\cite{ronneberger2015,zhou2018}. Swin Transformer (15,253,308 parameters) used a hierarchical shifted-window transformer backbone~\cite{liu2021} and a decoder to reconstruct the target image.

For each target modality, Single-target U-Net, U-Net++, and Swin Transformer predicted a mean intensity $\mu$ for each colour channel and a log-variance $s$ shared across channels at each pixel. Letting $y$ denote the measured intensity of the corresponding target channel and setting the stabilized predicted variance to $v=\exp(s)+10^{-6}$, we minimized the heteroscedastic Gaussian negative log-likelihood~\cite{nix1994}, omitting the additive constant:
\[
\mathcal{L}_{\mathrm{NLL}}
=\frac{1}{2}\left[\frac{(y-\mu)^2}{v}+\log v\right].
\]
The inverse variance down-weights residuals in regions of higher predicted uncertainty, while the $\log v$ term penalizes variance inflation. Multi-target U-Net used the same Gaussian loss for its UV output. Its PLH and PLV heads predicted the corresponding target intensities and were trained with equally weighted L1 losses.

For each target modality, the LDM paired a KL-regularized autoencoder (1,754,315 parameters) with an RGB-conditioned denoiser (21,051,204 parameters) operating in latent space~\cite{rombach2022}. The denoiser was trained to predict velocity~\cite{salimans2022}. Across architectures, we used AdamW~\cite{loshchilov2019} with an initial learning rate and weight decay of $10^{-4}$ each, a global batch size of 16, and gradient-norm clipping at 1. Each stage ran for up to 20 epochs, with a learning-rate reduction factor of 0.5, a patience of two validation epochs, and a minimum learning rate of $10^{-6}$. For Single-target U-Net, U-Net++, and Swin Transformer, we selected the checkpoint with the lowest L1 error for the corresponding target on the full validation set. For the LDM, we selected the autoencoder and denoiser checkpoints separately using the validation reconstruction L1 for that target. For Multi-target U-Net, we selected the checkpoint with the lowest equally weighted mean validation L1 across UV, PLH, and PLV.

At test time, the LDM used a fixed 20-step DDIM sampler~\cite{song2021} to generate one reconstruction per target modality from the same RGB input. For UV reconstruction, a separately trained uncertainty head used frozen LDM decoder features to estimate a residual standard deviation $\sigma$ at each pixel, shared across the three colour channels.

\subsection{Reconstruction and regional agreement}
Pixel reconstruction fidelity was quantified by L1 error, mean squared error (MSE), peak signal-to-noise ratio (PSNR, peak intensity 1), and structural similarity (SSIM, $11\times11$ Gaussian window with standard deviation 1.5 pixels) \cite{wang2004}. To evaluate native-resolution signal regions on the $1024\times1024$ model grid without hard boundary rounding, each native mask was centre-cropped and area-resampled to obtain fractional pixel coverage weights $w_i\in[0,1]$. Denoting channel-averaged absolute and squared residuals at pixel $i$ by $a_i$ and $q_i$, regional errors were computed as
\[
\mathrm{L1}_r=\frac{\sum_i w_i a_i}{\sum_i w_i},
\qquad
\mathrm{MSE}_r=\frac{\sum_i w_i q_i}{\sum_i w_i},
\]
where $r$ denotes the region. For each individual, regional PSNR was calculated from $\mathrm{MSE}_r$ using a peak intensity of 1:
\[
\mathrm{PSNR}_r = 10\log_{10}\!\left(\frac{1}{\mathrm{MSE}_r}\right)\ \mathrm{dB}.
\]
SSIM was computed separately for each colour channel. For a window centred at pixel $i$ in channel $c$, the local SSIM was
\[
s_{ic} =
\frac{(2\mu_x\mu_y+C_1)(2\sigma_{xy}+C_2)}
     {(\mu_x^2+\mu_y^2+C_1)(\sigma_x^2+\sigma_y^2+C_2)}.
\]
Here, $x$ and $y$ denote the measured and reconstructed intensities within the window. The means $\mu_x$ and $\mu_y$, variances $\sigma_x^2$ and $\sigma_y^2$, and covariance $\sigma_{xy}$ were computed using the Gaussian window defined above, with $C_1=0.01^2$ and $C_2=0.03^2$. Regional SSIM was obtained by averaging $s_{ic}$ over the three colour channels and all window centres with a complete $11\times11$ neighbourhood, weighting each centre by its fractional coverage $w_i$ in region $r$.

Anatomical-region agreement instead evaluates whether broad intensity averages match across larger facial zones. For each colour channel and anatomical region, we compared predicted and measured spatial means across individuals, defining bias as predicted minus measured intensity, and computed two-way mixed-effects, absolute-agreement, single-measure ICC(A,1)~\cite{shrout1979,mcgraw1996,koo2016} alongside Bland-Altman limits (bias $\pm1.96$ sample standard deviations of paired differences) \cite{bland1986}.

For each model, target modality, facial region, and colour channel, the paired regional mean intensities formed an $n\times2$ matrix, with one row per individual and one column for each measurement method (measured or reconstructed). The absolute-agreement, single-measure ICC was calculated as
\[
\mathrm{ICC(A,1)} =
\frac{\mathrm{MS}_I-\mathrm{MS}_E}
     {\mathrm{MS}_I+\mathrm{MS}_E+
      \frac{2}{n}(\mathrm{MS}_M-\mathrm{MS}_E)}.
\]
Here, $n$ is the number of individuals with paired measurements. In the two-way analysis of variance, $\mathrm{MS}_I$ is the mean square between individuals, $\mathrm{MS}_M$ is the mean square between the two measurement methods, and $\mathrm{MS}_E$ is the residual mean square.

\subsection{Object and localization measurements}
Discrete objects were extracted independently from measured and synthesized UV predictions on the $1024\times1024$ grid after thresholding fractional $F$ coverage at 0.5. Each object corresponded to an eight-connected component of the binary $P$ or $D$ mask. Anatomical assignment partitioned valid pixels sequentially in the order forehead, image-left cheek, image-right cheek, nose, and chin, placing any remaining pixels of $F$ (and any object whose rounded centroid fell outside $F$) into the remaining valid skin category (Fig.~\ref{fig:atlas}d).

We summarized object-level fidelity using object count, full-face area fraction (the number of detected signal pixels divided by $\lvert F\rvert$, the number of pixels in the binary valid-face mask), and contrast burden (summed signal contrast over valid facial area). For $P$, pixel contrast captured reddish-orange fluorescence excess as $\max(R-(G+B)/2,0)$; for $D$, contrast captured the larger positive deficit in a smoothed value channel relative to two Gaussian local backgrounds (scales in Supplementary Section~\ref{S-sec:supp-mask-qc}).

To assess coarse spatial detection without requiring one-to-one object alignment, we partitioned the model grid into non-overlapping $64\times64$ or $128\times128$ windows, retained windows with at least half their area inside $F$, labelled a window positive if measured UV contained any signal pixel, and scored windows by predicted signal coverage fraction for AUROC~\cite{davis2006,saito2015}, trapezoidal precision-recall area, and average precision.

Strict object localization matched predicted and measured centroids within Euclidean tolerances of 2, 5, and 10 pixels by maximizing the number of matched pairs and then minimizing their total distance. Precision required at least one predicted object, recall required at least one measured object, and mean centre error required at least one matched pair; Dice \cite{dice1945} and F1 were undefined when both masks were empty and zero when only one was empty. To separate learned spatial placement from chance overlap driven by object density, a conditional random-centre control preserved each model's predicted object count inside every anatomical region and averaged 10 uniform random placements over valid pixels.

\subsection{Sensitivity to blur and displacement}
Since a small displacement can alter pixel and structural similarity metrics \cite{sampat2009}, we tested whether minor misregistration or smoothing explains the porphyrin error gap by evaluating the saved UV predictions at five Gaussian smoothing scales and shifting them axially by 0, 1, 2, 3, or 5 pixels against fixed ground-truth masks and images, excluding a common 26-pixel outer border and averaging the four axial directions at each nonzero shift. At a smoothing scale of 0, we used the predicted UV image directly without additional blur. At the other four scales, the Gaussian kernel had a standard deviation of 0.5, 1, 2, or 4 pixels. Separately, to test whether optimal local alignment improves fidelity, we evaluated 121 integer translations within $\pm5$ pixels per axis without added blur, selected the offset minimizing full-face L1 per capture, and applied that offset uniformly to $P$, $D$, and $O$.

\subsection{Uncertainty assessment, interval calibration and image screening for UV reconstruction}
\label{sec:uncertainty-methods}

For each model, we compared the reconstructed UV image with the measured UV image from the same capture. Let $i$ index pixels and $c\in\{1,2,3\}$ index the red, green and blue channels. Let $y_{ic}$ and $\mu_{ic}$ denote the measured and reconstructed intensities, respectively, at pixel $i$ in channel $c$. Each pixel had a single predicted standard deviation $\sigma_i$ shared across the three channels. We defined the absolute error at pixel $i$ as the mean absolute error across channels, $e_i=\frac{1}{3}\sum_{c=1}^{3}|y_{ic}-\mu_{ic}|$. Within the porphyrin-signal region ($P$) and the UV-spot region ($D$) defined on measured UV, we calculated the mean predicted standard deviation for each capture, weighting each pixel by the fraction of its area covered by the region. To assess whether pixels with higher predicted uncertainty also had larger errors, we ranked $\sigma_i$ and $e_i$ separately within each nonempty region of each capture, assigning average ranks to tied values. We then calculated the Pearson correlation between the two sets of ranks using the same regional weights and averaged the resulting coefficients equally across captures for which the correlation was defined.

We used split conformal calibration~\cite{lei2018split} to construct prediction intervals for pixel intensities~\cite{angelopoulos2022imaging}. The held-out test set was retrospectively divided by capture into disjoint calibration and evaluation sets. After exclusion of captures without usable facial geometry, the two sets contained 10,712 and 10,710 captures, respectively. Before calibration, the Gaussian prediction interval for channel $c$ at pixel $i$ was $\mu_{ic}\pm1.96\sigma_i$. To calibrate its width, we first calculated the standardized absolute error, $|y_{ic}-\mu_{ic}|/\sigma_i$. Within each calibration capture, we calculated the weighted 95th percentile of this error separately in each nonempty region among $P$, $D$, other valid skin ($O$) and the full valid face ($F$). The three channels contributed equally, and each pixel was weighted by its fractional coverage within the region. The largest of the regional percentiles was the calibration score for that capture.

We estimated one interval-width multiplier $q$ per model. Let $n_{\mathrm{cal}}$ denote the number of calibration captures. We sorted their scores in ascending order and set $q$ to the score at rank $\lceil0.95(n_{\mathrm{cal}}+1)\rceil$, where $\lceil\cdot\rceil$ denotes rounding up to the nearest integer. The calibrated prediction interval for channel $c$ at pixel $i$ was therefore
\[
\bigl[\mu_{ic}-q\sigma_i,\ \mu_{ic}+q\sigma_i\bigr].
\]
In the evaluation set, we calculated regional coverage before and after calibration as the weighted proportion of measured channel intensities falling within their respective intervals. A capture met the joint coverage criterion if coverage reached at least 95\% in every nonempty region. We report the proportion of evaluation captures meeting this criterion.

For image screening, we used the 10,682 evaluation captures with a full-face uncertainty score and evaluable count and pixel errors for both signals across all five models. Each model scored a capture by the mean of $\sigma_i$ over $F$, weighted by fractional pixel coverage within $F$. We ranked captures in ascending order of this score~\cite{zaoui2020reject}, breaking ties by their original evaluation order, and retained the lowest-scoring 50\%, 80\%, 90\% or 100\%, rounding the number retained up to the nearest integer. The primary comparison used 80\% retention, corresponding to 8,546 captures per model. Within each model and retention level, we used the same retained captures to assess whole-face count error and regional pixel error for both porphyrin spots and UV spots. For each capture, count error was the absolute difference between the predicted and measured spot counts. Regional pixel error was the area-weighted mean of $e_i$ within $P$ or $D$.

For each model, signal and measurement task, let $\mathrm{MAE}_{\mathrm{all}}$ denote the mean absolute error across all 10,682 eligible captures and $\mathrm{MAE}_{\mathrm{retained}}$ the mean absolute error across the captures retained at a given retention level. Both means gave equal weight to each capture. We calculated the percentage reduction in error as
\[
\text{MAE reduction (\%)}
=
100\,\frac{\mathrm{MAE}_{\mathrm{all}}-\mathrm{MAE}_{\mathrm{retained}}}
          {\mathrm{MAE}_{\mathrm{all}}}.
\]
Positive values indicate lower mean error in the retained captures. For the reduction in regional pixel error at 80\% retention, we estimated 95\% confidence intervals using 4,000 paired bootstrap samples drawn with replacement at the capture level. In each bootstrap sample, we re-ranked the captures by full-face uncertainty and recalculated the error reduction using the full sample and its retained subset. The empirical quantiles at 2.5\% and 97.5\% defined the confidence limits.
\subsection{Statistics and reproducibility}
Summary means and between-capture sample standard deviations weighted all eligible captures equally. Confidence intervals used paired percentile bootstrap resampling over facial captures \cite{efron1979} with independent fixed seeds per analysis (2,000 draws for regional agreement, object quantification, localization, and alignment evaluations; 500 draws for primary local-presence windows), whereas MI standard deviations quantify variability across three pixel resamplings.

\section{Conclusion and Discussion}\label{sec:discussion}
SIIBA maps how the optical mechanism and measurement scale determine what an RGB photograph can recover from specialized UV and polarized imaging. Across 109,489 individuals, broadband RGB retained strong statistical coupling with polarized visible light while sharing little information with UV-excited porphyrin fluorescence. Five distinct models reflected this optical hierarchy in reconstruction error, yet preserved regional UV brightness averages even as porphyrin object counts, fluorescence burden, and spatial localization broke down. A visually convincing synthetic UV face therefore cannot be equated with faithful local quantification.

This empirical boundary aligns with the underlying skin optics. Both polarized and ordinary photographs record reflected visible light, with polarization reweighting surface specular reflection against subsurface scattering~\cite{anderson1991,jacques2002}. Melanin absorption contributes to pigmentation contrast across both visible and UV wavelengths~\cite{anderson1981}, and reflectance spectroscopy can distinguish its contribution to skin colour from that of scattering~\cite{bashkatov2005,zonios2001}. Follicular porphyrins behave differently, emitting visible reddish-orange fluorescence under near-UV or violet excitation~\cite{wang2012,patwardhan2017} rather than shaping broadband white-light reflectance directly. The measured MI ordering (high for RGB--PLH and RGB--PLV, intermediate for UV spots $D$, and lowest for porphyrin regions $P$) mirrors that optical divide. Across neighbour counts, sampling budgets, downsampling factors, and skin-tone strata, RGB--UV mutual information retained the regional ordering $P<D<O$. All five reconstruction models also showed their highest pixel errors in porphyrin regions. Together, these findings suggest that the bottleneck in reconstructing porphyrin fluorescence lies in the limited information about this signal available in an ordinary RGB photograph.

Measurement scale explains why encouraging regional metrics can mask severe object-level failure. Averaging over an anatomical zone such as the forehead or cheek discards spatial phase and integrates across thousands of background pixels, allowing the U-Net family to reach an ICC(A,1) of 0.868 for mean blue-channel UV intensity on the forehead in the primary UV analysis (0.856--0.868 in the matched polarized comparison) even when small fluorescent puncta are missed or displaced. This scale divergence reconciles prior reports that documented realistic synthesis and cheek pigment-area correlation~\cite{kojima2021} or crop-level porphyrin fluorescence correlation ($r=0.833$ when summing positive red-minus-green differences over each validation crop, despite displaced individual foci)~\cite{watanabe2024} with the breakdown observed here at follicular resolution. When evaluated across the full valid face, moderate agreement in porphyrin area fraction (ICC(A,1) up to 0.446) collapsed once weighted by fluorescence contrast (burden ICC(A,1) $\leq 0.073$), confirming that approximating coarse bright-region extent does not recover signal intensity.

Counting and matching individual foci revealed the mechanism behind this collapse. The four deterministic regression models severely under-predicted porphyrin counts, whereas LDM generated nearly four times as many candidate puncta as Single-target U-Net (averaging 198.143 detections per capture against a measured mean of 584.964), yet LDM's 5-pixel localization recall remained at 0.092, showing that diffusion sampling synthesized plausible high-frequency texture rather than recovering true follicular locations. UV spots occupied an intermediate regime with stronger count and burden agreement, though precise spatial localization remained difficult to recover.

These findings point to an information-driven acquisition strategy for clinical and cosmetic skin imaging. Where the task requires broad regional UV brightness or coarse pigmentation tone, RGB photography paired with image synthesis may suffice. Where visible surface-versus-subsurface separation is needed, polarized modes retain strong coupling with RGB while providing complementary views of reflection and scattering. When only RGB photographs are available, mean full-face predictive uncertainty can help researchers interpret spot counts obtained from reconstructed images. Among the retained low-uncertainty captures, whole-face count errors were lower on average for both porphyrin spots and UV spots. In those same captures, local intensity error decreased only in UV-spot regions. Where the task requires reliable follicular porphyrin counts, quantification of fluorescence burden, or precise localization of individual fluorescent spots, direct UV acquisition remains indispensable. Organizing imaging workflows into tiered protocols (RGB alone, RGB plus polarized light, and full multimodal acquisition with UV) thus provides a principled basis for routing hardware use, with operational thresholds and clinical endpoints to be evaluated prospectively.

The Dark ITA stratum included 10 captures that met the pixel-support criteria, leaving that group underpowered for population comparisons. With respect to spatial scale, mutual information was evaluated on local colour vectors on the native image grid, whereas neural reconstruction operated on $1024\times1024$ centre crops. While bounded rigid shifts within $\pm5$ pixels did not account for the porphyrin error gap, unmeasured non-rigid facial motion between sequential exposures and native-resolution contextual synthesis remain open questions. Finally, $P$ and $D$ regions were defined by automated UV detection rather than clinical annotation, and single-session repeat-capture reproducibility of measured fluorescence was not assessed.

Taken together, SIIBA establishes that the information boundary of RGB skin imaging is structured by optical physics and spatial scale. Predictive uncertainty provides a further guide to interpreting reconstructions, with the benefit of screening depending on the measurement task and the UV signal. Ordinary RGB photography supports broad regional UV assessment, but reliable quantification and localization of follicular porphyrin fluorescence still demand measured UV imaging.
\section*{Data availability}
The original facial images and capture-level data are available for
academic use upon application to the corresponding author and approval
of the request. Aggregate results are reported in the article and its
Supplementary Information.
\section*{Code availability}
The code used to perform the analyses and generate the figures in this study is publicly available at \url{https://github.com/rngfaker123/SIIBA}.
\section*{Acknowledgements}
This work is supported by The Chinese University of Hong Kong, Shenzhen (CUHK-Shenzhen), under Award No UDF01004172.
\bibliographystyle{IEEEtran}
\bibliography{refs}
\end{document}


\title{Supplementary Information for the Skin Image Information Boundary Atlas}
\author{Xinyuan~Zhang$^{1,\dagger}$, Haowei~Chen$^{2,\dagger}$,
Kun~Qin$^{3}$, Yujin~Zhang$^{4}$, Liang~Zhang$^{5}$,
and Juexiao~Zhou$^{1,*}$%
\IEEEcompsocitemizethanks{%
\IEEEcompsocthanksitem $^{1}$School of Data Science, The Chinese University of Hong Kong, Shenzhen, Guangdong 518172, China.
\IEEEcompsocthanksitem $^{2}$School of Systems Science and Engineering, Sun Yat-sen University, Guangzhou 510275, China.
\IEEEcompsocthanksitem $^{3}$Endymed Intelligent Manufacturing (Shanghai) Technology Co., Ltd., Shanghai, China.
\IEEEcompsocthanksitem $^{4}$Shanghai XingYan Medical Technology Co., Ltd., Shanghai, China.
\IEEEcompsocthanksitem $^{5}$Lifotronic Technology Co., Ltd., Shenzhen, China.
\IEEEcompsocthanksitem $^{\dagger}$Xinyuan Zhang and Haowei Chen contributed equally.
\IEEEcompsocthanksitem $^{*}$Correspondence to Juexiao Zhou (\href{mailto:juexiao.zhou@gmail.com}{juexiao.zhou@gmail.com}).
}}
\onecolumn
\maketitle
\renewcommand{\thetable}{S\arabic{table}}
\renewcommand{\thefigure}{S\arabic{figure}}
\setlength{\LTcapwidth}{0.94\linewidth}
\section{Cohort, image dimensions and quality control}\label{sec:supp-flow}
Tables~\ref{tab:rev-cohort} and~\ref{tab:rev-dimensions} give the participant totals for each analysis and the native image dimensions.
\begingroup
\footnotesize
\setlength{\tabcolsep}{4pt}
\renewcommand{\arraystretch}{1.14}
\begin{longtable}{@{}p{.32\linewidth}rp{.51\linewidth}@{}}
\caption{Cohort construction and analysis populations. Counts are individuals unless the row specifies images.}\label{tab:rev-cohort}\\
\toprule
Stage & Number & Eligibility or use \\
\midrule
\endfirsthead
\multicolumn{3}{@{}l}{\tablename~\thetable\ (continued)}\\
\toprule
Stage & Number & Eligibility or use \\
\midrule
\endhead
\bottomrule
\endfoot
Initial four-modality cohort & 115,382 & One four-image set per individual. \\
Images passing complete JPEG decoding & 461,528 & Image-level integrity check. \\
Black or near-constant-target exclusions & 38 & Black or nearly uniform target image. \\
Exact four-modality duplicate exclusion & 1 & Four-image set identical to another set. \\
Eligible before light-leakage cleaning & 115,343 & Eligible after initial exclusions. \\
Light-leakage exclusions & 5,854 & Removed before the final split. The next four rows give the exclusion routes. \\
Initial manual review & 1,362 & Source of light-leakage exclusion. \\
Previously confirmed reference cases & 2 & Source of light-leakage exclusion. \\
Manual review after classifier screening & 434 & Source of light-leakage exclusion. \\
Batch exclusion above the high-probability cutoff & 4,056 & Source of light-leakage exclusion. \\
Curated cohort & 109,489 & Individuals contributing one four-image set each. \\
Training set & 76,642 & Model fitting. \\
Validation set & 10,948 & Model selection. \\
Held-out test set & 21,899 & Held-out evaluation. \\
Principal mutual-information analysis & 19,651 & Individuals eligible for all principal MI comparisons. \\
Resolution sensitivity & 1,000 & First eligible individuals in reproducible hash-based pseudorandom order, with at least 1,000 pixels per region at each of four scales. \\
ITA-stratified MI & 19,645 & Eligible for ITA and minimum region-pixel requirements. \\
ITA exclusions & 2,254 & Comprises the following unclassified and region-size exclusions. \\
Unclassified ITA & 484 & Failed or unavailable ITA classification. \\
Insufficient region pixels for ITA analysis & 1,770 & Insufficient pixels in at least one required region. \\
Regional agreement, objects, localization & 21,422 & Usable facial geometry for regional and object-level analyses. \\
Missing usable facial geometry & 477 & Excluded from geometry-dependent analyses. \\
Invalid landmark geometry & 286 & Subset of individuals without usable facial geometry. \\
No unique detected face & 191 & Subset of individuals without usable facial geometry. \\
Localization recall, $P$ & 20,475 & Requires a measured porphyrin object on the model grid. Excludes 947 geometry-eligible individuals. \\
Localization recall, $D$ & 21,419 & Requires a measured UV-spot object on the model grid. Excludes three geometry-eligible individuals. \\
Displacement and blur, usable geometry & 21,422 & Same starting cohort as regional agreement and localization. \\
Baseline L1, $P$ & 21,379 & Excludes 43 empty porphyrin-region supports. \\
Baseline L1, $D$ & 21,418 & Excludes 4 empty UV-spot-region supports. \\
Baseline L1, $O$ and $F$ & 21,422 & No empty region supports for these endpoints. \\
Uncertainty calibration & 10,712 & Geometry-eligible individuals in the calibration split. \\
Uncertainty evaluation & 10,710 & Geometry-eligible individuals in the separate evaluation split. \\
Eligible for uncertainty screening & 10,682 & Common cohort with full-face scores and count and pixel errors for both signals and all five models. \\
Retained at 80\% per model & 8,546 & Lowest mean full-face predicted uncertainty for the corresponding model. \\
\end{longtable}
\endgroup

\begingroup
\footnotesize
\setlength{\tabcolsep}{6pt}
\renewcommand{\arraystretch}{1.14}
\begin{longtable}{@{}lrrrr@{}}
\caption{Native image dimensions by dataset split. Each individual contributed one set of four paired images.}\label{tab:rev-dimensions}\\
\toprule
Native width $\times$ height (pixels) & Training & Validation & Test & Total \\
\midrule
\endfirsthead
\multicolumn{5}{@{}l}{\tablename~\thetable\ (continued)}\\
\toprule
Native width $\times$ height (pixels) & Training & Validation & Test & Total \\
\midrule
\endhead
\bottomrule
\endfoot
$8000\times4000$ & 73,139 & 10,436 & 20,924 & 104,499 \\
$9728\times4864$ & 3,491 & 512 & 974 & 4,977 \\
$5444\times4684$ & 1 & 0 & 0 & 1 \\
$5446\times4684$ & 0 & 0 & 1 & 1 \\
$5508\times4684$ & 1 & 0 & 0 & 1 \\
$5629\times4684$ & 1 & 0 & 0 & 1 \\
$5692\times4684$ & 1 & 0 & 0 & 1 \\
$5723\times4684$ & 1 & 0 & 0 & 1 \\
$5740\times4684$ & 1 & 0 & 0 & 1 \\
$5954\times4684$ & 1 & 0 & 0 & 1 \\
$5969\times4684$ & 1 & 0 & 0 & 1 \\
$6051\times4684$ & 1 & 0 & 0 & 1 \\
$6079\times4684$ & 1 & 0 & 0 & 1 \\
$6099\times4684$ & 1 & 0 & 0 & 1 \\
$6415\times4684$ & 1 & 0 & 0 & 1 \\
Total & 76,642 & 10,948 & 21,899 & 109,489 \\
\end{longtable}
\endgroup

\subsection{Light-leakage screening}\label{sec:supp-qc}

An Extra Trees classifier estimated the probability of light leakage from image thumbnails. At a score of approximately 0.01406, the screening rule achieved at least 0.98 recall on the calibration data. Records above this cutoff were eligible for review. A second cutoff of approximately 0.40934 achieved at least 0.80 precision and identified the group considered for batch exclusion. After screening, 73,664 captures remained unreviewed and were retained. Supplementary Table~\ref{tab:rev-cohort} gives the numbers excluded by manual review and by the high-probability rule.

Pairwise split-integrity audits compared training, validation, and test partitions on sample identifiers, folder-derived capture identifiers, directory paths, and exact image hashes, confirming zero overlap across every pair of splits.

\subsection{Facial masks and detector checks}\label{sec:supp-mask-qc}

Within the valid facial domain, the porphyrin detector traced the external contour of each connected colour-band candidate with contour area of at least one native pixel squared. After suppression of nearby centroids, the intersection of the filled contours with the union of the bands defined $P$. Each triplet below gives one inclusive hue, saturation, and value band in the OpenCV 8-bit HSV encoding.

\begin{center}
\begin{tabular}{ccc@{\hspace{2em}}ccc}
\toprule
Hue & Saturation & Value & Hue & Saturation & Value \\
\midrule
0--15 & 80--190 & 125--255 & 8--13 & 90--230 & 85--230 \\
10--20 & 25--60 & 130--210 & 100--160 & 25--40 & 100--255 \\
0--10 & 25--40 & 130--200 & 100--160 & 30--60 & 100--255 \\
20--90 & 25--50 & 150--255 & 0--20 & 25--255 & 200--255 \\
8--13 & 40--90 & 85--230 & 5--18 & 50--80 & 60--120 \\
150--170 & 30--90 & 90--180 &  &  &  \\
\bottomrule
\end{tabular}
\end{center}

The native UV-spot detector formed dark candidates from the largest colour-channel value at each pixel, $V=\max(R,G,B)$. In the archived detector, the default smoothing scale for $S=G_3*V$ was 3 native pixels. For each local background $L=G_a*S$, with $a=20$ or $60$ native pixels, an intensity band selected pixels satisfying $V>20$, $L-S\geq t$, and $L-S\geq q\max(L,1)$. The two $(t,q)$ settings were $(6,0.04)$ and $(10,0.07)$ on the 8-bit value scale. The resulting contours supplied dark candidates. Component filtering assessed the dark core against surrounding skin, excluded anatomical structures and red fluorescence, and removed an entire spot when its filled footprint intersected porphyrin support. The surviving spot pixels defined $D$, with $O=F\setminus(P\cup D)$.

For pixel-level comparisons, we centre-cropped the native binary masks and resampled them by area. The resulting fractional weights for $P$, $D$, and $O$ summed to the weight for $F$ at each model-grid pixel. Repeating native mask generation on 11 captures reproduced the archived masks. The separate model-grid object detector passed its fixed-threshold implementation check on eight prespecified validation captures.

For object analysis, let $V$ denote the UV value channel and $S=G_{3}*V$ its Gaussian-smoothed counterpart, where $G_{a}$ denotes a Gaussian kernel with native-equivalent standard deviation $a$ pixels scaled to the model grid. Contrast burden in $D$ was then computed over its binary object mask relative to two local background scales:
\[
B_D=\frac{\displaystyle\sum_{i\in D}
 \max\!\bigl\{(G_{20}*S)_i-S_i,\,(G_{60}*S)_i-S_i,\,0\bigr\}}
 {|F|},
\]
where $|F|$ is the pixel count of the common valid facial domain; identical computations were applied separately to measured and synthesized UV images.

\section{Mutual information across modalities, resolutions and skin tones}\label{sec:supp-mi}
Tables~\ref{tab:rev-mi}--\ref{tab:rev-ita} report regional mutual information, sensitivity to estimator settings and sampling, and results across image resolutions and individual typology angle strata \cite{kraskov2004,delbino2006}. Throughout, $P$ denotes the porphyrin-signal region, $D$ the UV-spot region, $O$ other valid skin and $F$ the full valid face.
\begingroup
\footnotesize
\setlength{\tabcolsep}{4pt}
\renewcommand{\arraystretch}{1.14}
\begin{longtable}{@{}llrccc@{}}
\caption{Regional mutual information (MI) between RGB and each target. Values are pooled estimates in bits (mean $\pm$ sample SD across three pixel resamplings). Point budgets apply to each region of each individual. In a separate within-individual analysis at 1,000 pixels, the median full-face difference, MI(RGB, PLH) minus MI(RGB, UV), was 1.291 bits (two-sided exact sign test, $p<0.001$).}\label{tab:rev-mi}\\
\toprule
Pair & Region & Individuals & 100 pixels & 500 pixels & 1,000 pixels \\
\midrule
\endfirsthead
\multicolumn{6}{@{}l}{\tablename~\thetable\ (continued)}\\
\toprule
Pair & Region & Individuals & 100 pixels & 500 pixels & 1,000 pixels \\
\midrule
\endhead
\bottomrule
\endfoot
RGB--UV & P & 19,651 & 0.4186 $\pm$ 0.0005 & 0.4234 $\pm$ 0.0005 & 0.4257 $\pm$ 0.0004 \\
& D & 19,651 & 0.7909 $\pm$ 0.0004 & 0.7961 $\pm$ 0.0001 & 0.7979 $\pm$ 0.0003 \\
& O & 19,651 & 1.0631 $\pm$ 0.0013 & 1.0681 $\pm$ 0.0006 & 1.0699 $\pm$ 0.0003 \\
& F & 19,651 & 1.0585 $\pm$ 0.0009 & 1.0635 $\pm$ 0.0004 & 1.0649 $\pm$ 0.0003 \\
RGB--PLH & P & 19,651 & 2.9394 $\pm$ 0.0029 & 2.9619 $\pm$ 0.0005 & 2.9678 $\pm$ 0.0001 \\
& D & 19,651 & 3.4951 $\pm$ 0.0011 & 3.5207 $\pm$ 0.0005 & 3.5276 $\pm$ 0.0002 \\
& O & 19,651 & 3.7326 $\pm$ 0.0005 & 3.7591 $\pm$ 0.0008 & 3.7662 $\pm$ 0.0003 \\
& F & 19,651 & 3.7306 $\pm$ 0.0019 & 3.7566 $\pm$ 0.0005 & 3.7631 $\pm$ 0.0004 \\
RGB--PLV & P & 19,651 & 2.8903 $\pm$ 0.0011 & 2.9213 $\pm$ 0.0007 & 2.9319 $\pm$ 0.0009 \\
& D & 19,651 & 3.5457 $\pm$ 0.0011 & 3.5748 $\pm$ 0.0008 & 3.5826 $\pm$ 0.0002 \\
& O & 19,651 & 3.6527 $\pm$ 0.0003 & 3.6810 $\pm$ 0.0003 & 3.6888 $\pm$ 0.0005 \\
& F & 19,651 & 3.6554 $\pm$ 0.0011 & 3.6828 $\pm$ 0.0007 & 3.6902 $\pm$ 0.0009 \\
\end{longtable}
\endgroup

\begingroup
\footnotesize
\setlength{\tabcolsep}{3pt}
\renewcommand{\arraystretch}{1.14}
\begin{longtable}{@{}lccccc@{}}
\caption{Mutual information across estimator settings and cohort sizes. Values are bits (mean $\pm$ sample SD across three pixel resamplings), using 1,000 pixels per region per individual. Part A uses all 19,651 eligible individuals. Part B fixes $k=5$ and uses 1,965, 5,895, 9,825, 13,755 and 19,651 individuals in ascending order of cohort fraction.}\label{tab:rev-mi-sensitivity}\\
\toprule
\addlinespace[3pt]\multicolumn{6}{@{}l}{\textbf{A. Number of nearest neighbours}} \\*
Pair and region & $k=1$ & $k=3$ & $k=5$ & $k=10$ & $k=20$ \\
\midrule
\endfirsthead
\multicolumn{6}{@{}l}{\tablename~\thetable\ (continued)}\\
\toprule
\addlinespace[3pt]\multicolumn{6}{@{}l}{\textbf{A. Number of nearest neighbours}} \\*
Pair and region & $k=1$ & $k=3$ & $k=5$ & $k=10$ & $k=20$ \\
\midrule
\endhead
\bottomrule
\endfoot
RGB--UV P & 0.4342 $\pm$ 0.0007 & 0.4277 $\pm$ 0.0004 & 0.4257 $\pm$ 0.0004 & 0.4232 $\pm$ 0.0004 & 0.4211 $\pm$ 0.0004 \\
RGB--UV D & 0.8027 $\pm$ 0.0004 & 0.7992 $\pm$ 0.0004 & 0.7979 $\pm$ 0.0003 & 0.7962 $\pm$ 0.0002 & 0.7944 $\pm$ 0.0003 \\
RGB--UV O & 1.0719 $\pm$ 0.0004 & 1.0706 $\pm$ 0.0004 & 1.0699 $\pm$ 0.0003 & 1.0686 $\pm$ 0.0003 & 1.0667 $\pm$ 0.0003 \\
RGB--UV F & 1.0668 $\pm$ 0.0005 & 1.0657 $\pm$ 0.0004 & 1.0649 $\pm$ 0.0003 & 1.0636 $\pm$ 0.0002 & 1.0617 $\pm$ 0.0001 \\
RGB--PLH P & 2.9799 $\pm$ 0.0009 & 2.9722 $\pm$ 0.0002 & 2.9678 $\pm$ 0.0001 & 2.9606 $\pm$ 0.0002 & 2.9518 $\pm$ 0.0004 \\
RGB--PLH D & 3.5364 $\pm$ 0.0005 & 3.5314 $\pm$ 0.0004 & 3.5276 $\pm$ 0.0002 & 3.5206 $\pm$ 0.0001 & 3.5118 $\pm$ 0.0001 \\
RGB--PLH O & 3.7755 $\pm$ 0.0006 & 3.7701 $\pm$ 0.0004 & 3.7662 $\pm$ 0.0003 & 3.7590 $\pm$ 0.0003 & 3.7496 $\pm$ 0.0003 \\
RGB--PLH F & 3.7717 $\pm$ 0.0003 & 3.7670 $\pm$ 0.0002 & 3.7631 $\pm$ 0.0004 & 3.7559 $\pm$ 0.0004 & 3.7464 $\pm$ 0.0004 \\
\end{longtable}
\endgroup
\begingroup
\footnotesize
\setlength{\tabcolsep}{3pt}
\renewcommand{\arraystretch}{1.14}
\addtocounter{table}{-1}
\renewcommand{\theHtable}{revcont.rev-mi-sensitivity.b}
\begin{longtable}{@{}lccccc@{}}
\multicolumn{6}{@{}l}{\tablename~\thetable\ (continued)}\\
\toprule
\addlinespace[3pt]\multicolumn{6}{@{}l}{\textbf{B. Fraction of eligible individuals}} \\*
Pair and region & 10\% & 30\% & 50\% & 70\% & 100\% \\
\midrule
\endfirsthead
\multicolumn{6}{@{}l}{\tablename~\thetable\ (continued)}\\
\toprule
\addlinespace[3pt]\multicolumn{6}{@{}l}{\textbf{B. Fraction of eligible individuals}} \\*
Pair and region & 10\% & 30\% & 50\% & 70\% & 100\% \\
\midrule
\endhead
\bottomrule
\endfoot
RGB--UV P & 0.4521 $\pm$ 0.0002 & 0.4407 $\pm$ 0.0004 & 0.4310 $\pm$ 0.0005 & 0.4276 $\pm$ 0.0004 & 0.4257 $\pm$ 0.0004 \\
RGB--UV D & 0.8245 $\pm$ 0.0009 & 0.8100 $\pm$ 0.0006 & 0.8031 $\pm$ 0.0006 & 0.7990 $\pm$ 0.0005 & 0.7979 $\pm$ 0.0003 \\
RGB--UV O & 1.0763 $\pm$ 0.0010 & 1.0771 $\pm$ 0.0006 & 1.0733 $\pm$ 0.0002 & 1.0697 $\pm$ 0.0004 & 1.0699 $\pm$ 0.0003 \\
RGB--UV F & 1.0708 $\pm$ 0.0004 & 1.0716 $\pm$ 0.0003 & 1.0680 $\pm$ 0.0004 & 1.0646 $\pm$ 0.0007 & 1.0649 $\pm$ 0.0003 \\
RGB--PLH P & 2.9636 $\pm$ 0.0009 & 2.9632 $\pm$ 0.0005 & 2.9594 $\pm$ 0.0004 & 2.9633 $\pm$ 0.0001 & 2.9678 $\pm$ 0.0001 \\
RGB--PLH D & 3.5042 $\pm$ 0.0014 & 3.5225 $\pm$ 0.0004 & 3.5242 $\pm$ 0.0007 & 3.5222 $\pm$ 0.0001 & 3.5276 $\pm$ 0.0002 \\
RGB--PLH O & 3.7337 $\pm$ 0.0017 & 3.7594 $\pm$ 0.0011 & 3.7611 $\pm$ 0.0006 & 3.7603 $\pm$ 0.0003 & 3.7662 $\pm$ 0.0003 \\
RGB--PLH F & 3.7313 $\pm$ 0.0018 & 3.7570 $\pm$ 0.0006 & 3.7580 $\pm$ 0.0004 & 3.7570 $\pm$ 0.0003 & 3.7631 $\pm$ 0.0004 \\
\end{longtable}
\endgroup

\begingroup
\footnotesize
\setlength{\tabcolsep}{5pt}
\renewcommand{\arraystretch}{1.14}
\begin{longtable}{@{}llcccc@{}}
\caption{Mutual information for six modality pairs at four image resolutions in the same 1,000 individuals. The factors apply to both image width and height. Regions $P$ and $D$ were redetected on each downsampled UV grid. At each scale, 1,000 pixels were sampled per region per individual. Values are bits (mean $\pm$ sample SD across three pixel resamplings).}\label{tab:rev-resolution}\\
\toprule
Modality pair & Region & Native & $1/2$ & $1/4$ & $1/8$ \\
\midrule
\endfirsthead
\multicolumn{6}{@{}l}{\tablename~\thetable\ (continued)}\\
\toprule
Modality pair & Region & Native & $1/2$ & $1/4$ & $1/8$ \\
\midrule
\endhead
\bottomrule
\endfoot
RGB--UV & P & 0.560 $\pm$ 0.001 & 0.578 $\pm$ 0.002 & 0.660 $\pm$ 0.001 & 0.838 $\pm$ 0.000 \\
RGB--UV & D & 0.890 $\pm$ 0.003 & 0.927 $\pm$ 0.002 & 1.003 $\pm$ 0.001 & 1.178 $\pm$ 0.001 \\
RGB--UV & O & 1.165 $\pm$ 0.001 & 1.174 $\pm$ 0.000 & 1.226 $\pm$ 0.001 & 1.368 $\pm$ 0.001 \\
RGB--UV & F & 1.157 $\pm$ 0.000 & 1.173 $\pm$ 0.001 & 1.224 $\pm$ 0.002 & 1.364 $\pm$ 0.003 \\
RGB--PLH & P & 2.975 $\pm$ 0.001 & 3.158 $\pm$ 0.005 & 3.642 $\pm$ 0.004 & 4.454 $\pm$ 0.002 \\
RGB--PLH & D & 3.490 $\pm$ 0.004 & 3.688 $\pm$ 0.003 & 4.179 $\pm$ 0.003 & 4.945 $\pm$ 0.003 \\
RGB--PLH & O & 3.725 $\pm$ 0.001 & 3.904 $\pm$ 0.002 & 4.383 $\pm$ 0.002 & 5.128 $\pm$ 0.003 \\
RGB--PLH & F & 3.720 $\pm$ 0.003 & 3.903 $\pm$ 0.002 & 4.388 $\pm$ 0.001 & 5.127 $\pm$ 0.002 \\
\end{longtable}
\endgroup

\begingroup
\footnotesize
\setlength{\tabcolsep}{5pt}
\renewcommand{\arraystretch}{1.14}
\begin{longtable}{@{}llrrr@{}}
\caption{Individual typology angle (ITA), eligible individuals and regional mutual information by skin-tone stratum. Part A gives eligibility before and after the minimum regional pixel requirement. Part B gives mean MI in bits $\pm$ sample SD across three draws of 1,000 pixels per region per individual.}\label{tab:rev-ita}\\
\toprule
\addlinespace[3pt]\multicolumn{5}{@{}l}{\textbf{A. Eligibility by skin-tone stratum}} \\*
Stratum & ITA (degrees) & Test & Eligible & Excluded \\
\midrule
\endfirsthead
\multicolumn{5}{@{}l}{\tablename~\thetable\ (continued)}\\
\toprule
\addlinespace[3pt]\multicolumn{5}{@{}l}{\textbf{A. Eligibility by skin-tone stratum}} \\*
Stratum & ITA (degrees) & Test & Eligible & Excluded \\
\midrule
\endhead
\bottomrule
\endfoot
Very light & $\mathrm{ITA} > 55$ & 329 & 309 & 20 \\
Light & $41 < \mathrm{ITA} \leq 55$ & 2,652 & 2,498 & 154 \\
Intermediate & $28 < \mathrm{ITA} \leq 41$ & 6,426 & 5,979 & 447 \\
Tan & $10 < \mathrm{ITA} \leq 28$ & 8,870 & 8,056 & 814 \\
Brown & $-30 < \mathrm{ITA} \leq 10$ & 3,125 & 2,793 & 332 \\
Dark & $\mathrm{ITA} \leq -30$ & 13 & 10 & 3 \\
Unclassified & ITA unavailable & 484 & 0 & 484 \\
Total & --- & 21,899 & 19,645 & 2,254 \\
\end{longtable}
\endgroup
\begingroup
\footnotesize
\setlength{\tabcolsep}{3pt}
\renewcommand{\arraystretch}{1.14}
\addtocounter{table}{-1}
\renewcommand{\theHtable}{revcont.rev-ita.b}
\begin{longtable}{@{}llrcccc@{}}
\multicolumn{7}{@{}l}{\tablename~\thetable\ (continued)}\\
\toprule
\addlinespace[3pt]\multicolumn{7}{@{}l}{\textbf{B. Mutual information by skin-tone stratum}} \\*
Pair & Stratum & Eligible & $P$ & $D$ & $O$ & $F$ \\
\midrule
\endfirsthead
\multicolumn{7}{@{}l}{\tablename~\thetable\ (continued)}\\
\toprule
\addlinespace[3pt]\multicolumn{7}{@{}l}{\textbf{B. Mutual information by skin-tone stratum}} \\*
Pair & Stratum & Eligible & $P$ & $D$ & $O$ & $F$ \\
\midrule
\endhead
\bottomrule
\endfoot
RGB--UV & Very light & 309 & 0.5009 $\pm$ 0.0051 & 0.9392 $\pm$ 0.0008 & 1.1129 $\pm$ 0.0021 & 1.1000 $\pm$ 0.0013 \\
& Light & 2,498 & 0.4200 $\pm$ 0.0014 & 0.7805 $\pm$ 0.0005 & 1.0009 $\pm$ 0.0005 & 0.9932 $\pm$ 0.0008 \\
& Intermediate & 5,979 & 0.3823 $\pm$ 0.0005 & 0.7122 $\pm$ 0.0016 & 0.9587 $\pm$ 0.0007 & 0.9542 $\pm$ 0.0005 \\
& Tan & 8,056 & 0.3639 $\pm$ 0.0002 & 0.6648 $\pm$ 0.0002 & 0.9465 $\pm$ 0.0007 & 0.9429 $\pm$ 0.0005 \\
& Brown & 2,793 & 0.3226 $\pm$ 0.0002 & 0.6382 $\pm$ 0.0010 & 0.9410 $\pm$ 0.0001 & 0.9382 $\pm$ 0.0001 \\
& Dark & 10 & 0.3874 $\pm$ 0.0114 & 0.9600 $\pm$ 0.0278 & 1.1733 $\pm$ 0.0275 & 1.1746 $\pm$ 0.0135 \\
RGB--PLH & Very light & 309 & 2.9375 $\pm$ 0.0073 & 3.4424 $\pm$ 0.0055 & 3.5682 $\pm$ 0.0052 & 3.5662 $\pm$ 0.0030 \\
& Light & 2,498 & 2.9802 $\pm$ 0.0007 & 3.4549 $\pm$ 0.0006 & 3.6233 $\pm$ 0.0017 & 3.6217 $\pm$ 0.0005 \\
\end{longtable}
\endgroup

\clearpage
\section{Reconstruction and agreement in regional mean intensity}\label{sec:supp-agreement}
Tables~\ref{tab:rev-reconstruction}--\ref{tab:rev-intensity} compare error across target modalities and agreement in regional measurements. Structural similarity, absolute-agreement intraclass correlation and limits of agreement follow the definitions used in the main Methods \cite{wang2004,mcgraw1996,bland1986}.
\begingroup
\footnotesize
\setlength{\tabcolsep}{4pt}
\renewcommand{\arraystretch}{1.14}
\begin{longtable}{@{}lllrccc@{}}
\caption{Regional RGB reconstruction accuracy in all five models. L1 is mean absolute pixel error on the encoded intensity scale, PSNR is peak signal-to-noise ratio in decibels and SSIM is structural similarity. Entries are means $\pm$ between-individual sample SD. $P$, porphyrin region, $D$, UV-spot region, $O$, other valid skin, and $F$, full valid face.}\label{tab:rev-reconstruction}\\
\toprule
Model & Target & Region & Individuals & L1 & PSNR (dB) & SSIM \\
\midrule
\endfirsthead
\multicolumn{7}{@{}l}{\tablename~\thetable\ (continued)}\\
\toprule
Model & Target & Region & Individuals & L1 & PSNR (dB) & SSIM \\
\midrule
\endhead
\bottomrule
\endfoot
Single-target U-Net & UV & P & 21,379 & 0.088 $\pm$ 0.031 & 18.33 $\pm$ 2.77 & 0.516 $\pm$ 0.077 \\
Single-target U-Net & UV & D & 21,418 & 0.043 $\pm$ 0.020 & 26.17 $\pm$ 2.92 & 0.699 $\pm$ 0.041 \\
Single-target U-Net & UV & O & 21,422 & 0.041 $\pm$ 0.018 & 25.77 $\pm$ 2.75 & 0.694 $\pm$ 0.047 \\
Single-target U-Net & UV & F & 21,422 & 0.042 $\pm$ 0.018 & 25.58 $\pm$ 2.77 & 0.693 $\pm$ 0.048 \\
Single-target U-Net & PLH & P & 21,379 & 0.019 $\pm$ 0.006 & 31.91 $\pm$ 2.19 & 0.802 $\pm$ 0.074 \\
Single-target U-Net & PLH & D & 21,418 & 0.017 $\pm$ 0.004 & 32.91 $\pm$ 1.83 & 0.808 $\pm$ 0.059 \\
Single-target U-Net & PLH & O & 21,422 & 0.017 $\pm$ 0.004 & 32.48 $\pm$ 1.66 & 0.805 $\pm$ 0.053 \\
Single-target U-Net & PLH & F & 21,422 & 0.017 $\pm$ 0.004 & 32.49 $\pm$ 1.66 & 0.805 $\pm$ 0.053 \\
\end{longtable}
\endgroup

\begingroup
\footnotesize
\setlength{\tabcolsep}{5pt}
\renewcommand{\arraystretch}{1.14}
\begin{longtable}{@{}llccc@{}}
\caption{Paired differences in full-face reconstruction error across 21,422 individuals. The UV and polarized columns show the mean L1 error in the same individuals. The paired difference is UV L1 minus polarized L1, averaged across individuals, with a paired 95\% bootstrap confidence interval (CI).}\label{tab:rev-paired-l1}\\
\toprule
Model & Target & UV L1 & Polarized L1 & Difference [95\% CI] \\
\midrule
\endfirsthead
\multicolumn{5}{@{}l}{\tablename~\thetable\ (continued)}\\
\toprule
Model & Target & UV L1 & Polarized L1 & Difference [95\% CI] \\
\midrule
\endhead
\bottomrule
\endfoot
Single-target U-Net & PLH & 0.0419 & 0.0173 & 0.0246 [0.0243, 0.0248] \\
Single-target U-Net & PLV & 0.0419 & 0.0150 & 0.0268 [0.0266, 0.0271] \\
Multi-target U-Net & PLH & 0.0432 & 0.0183 & 0.0248 [0.0246, 0.0251] \\
Multi-target U-Net & PLV & 0.0432 & 0.0175 & 0.0256 [0.0254, 0.0259] \\
U-Net++ & PLH & 0.0426 & 0.0174 & 0.0252 [0.0250, 0.0255] \\
U-Net++ & PLV & 0.0426 & 0.0150 & 0.0277 [0.0274, 0.0279] \\
Swin Transformer & PLH & 0.0533 & 0.0165 & 0.0369 [0.0365, 0.0372] \\
Swin Transformer & PLV & 0.0533 & 0.0139 & 0.0394 [0.0391, 0.0398] \\
Latent diffusion model & PLH & 0.0617 & 0.0194 & 0.0423 [0.0419, 0.0426] \\
Latent diffusion model & PLV & 0.0617 & 0.0163 & 0.0454 [0.0450, 0.0458] \\
\end{longtable}
\endgroup

\begingroup
\footnotesize
\setlength{\tabcolsep}{3pt}
\renewcommand{\arraystretch}{1.04}
\begin{longtable}{@{}llccc@{}}
\caption{Agreement between reconstructed and measured regional mean intensities in 21,422 individuals. Part A gives absolute-agreement, single-measure ICC(A,1) for the red, green and blue channels in the matched UV, PLH and PLV comparison, using the common facial-region partition. Part B reports the primary UV-only evaluation using its original facial-region masks. It gives ICC(A,1), the mean reconstructed minus measured intensity (bias), and the sample standard deviation (SD) of the differences, each with a 95\% CI. The channel mean is the arithmetic mean of the three colour channels.}\label{tab:rev-intensity}\\
\toprule
\addlinespace[3pt]\multicolumn{5}{@{}l}{\textbf{A. Matched multimodal comparison}} \\*
Model & Region & UV (R / G / B) & PLH (R / G / B) & PLV (R / G / B) \\
\midrule
\endfirsthead
\multicolumn{5}{@{}l}{\tablename~\thetable\ (continued)}\\
\toprule
\addlinespace[3pt]\multicolumn{5}{@{}l}{\textbf{A. Matched multimodal comparison}} \\*
Model & Region & UV (R / G / B) & PLH (R / G / B) & PLV (R / G / B) \\
\midrule
\endhead
\bottomrule
\endfoot
Single-target U-Net & Forehead & 0.777 / 0.871 / 0.868 & 0.983 / 0.984 / 0.987 & 0.972 / 0.980 / 0.984 \\
Single-target U-Net & Image-left cheek & 0.768 / 0.852 / 0.844 & 0.972 / 0.980 / 0.982 & 0.956 / 0.975 / 0.980 \\
Single-target U-Net & Image-right cheek & 0.764 / 0.847 / 0.839 & 0.969 / 0.976 / 0.980 & 0.952 / 0.971 / 0.978 \\
Single-target U-Net & Nose & 0.728 / 0.839 / 0.849 & 0.957 / 0.974 / 0.979 & 0.927 / 0.966 / 0.974 \\
Single-target U-Net & Chin & 0.697 / 0.855 / 0.831 & 0.988 / 0.989 / 0.988 & 0.984 / 0.986 / 0.985 \\
Single-target U-Net & Full valid face & 0.769 / 0.860 / 0.857 & 0.969 / 0.978 / 0.982 & 0.950 / 0.973 / 0.981 \\
Multi-target U-Net & Forehead & 0.773 / 0.874 / 0.868 & 0.970 / 0.977 / 0.979 & 0.951 / 0.967 / 0.969 \\
Multi-target U-Net & Image-left cheek & 0.761 / 0.853 / 0.839 & 0.949 / 0.969 / 0.971 & 0.920 / 0.956 / 0.961 \\
\end{longtable}
\endgroup
\begingroup
\footnotesize
\setlength{\tabcolsep}{3pt}
\renewcommand{\arraystretch}{1.04}
\addtocounter{table}{-1}
\renewcommand{\theHtable}{revcont.rev-intensity.1}
\begin{longtable}{@{}llccc@{}}
\multicolumn{5}{@{}l}{\tablename~\thetable\ (continued)}\\
\toprule
\addlinespace[3pt]\multicolumn{5}{@{}l}{\textbf{B. Primary UV-only evaluation, Single-target U-Net}} \\*
Region & Channel & ICC(A,1) [95\% CI] & Bias [95\% CI] & SD [95\% CI] \\
\midrule
\endfirsthead
\multicolumn{5}{@{}l}{\tablename~\thetable\ (continued)}\\
\toprule
\addlinespace[3pt]\multicolumn{5}{@{}l}{\textbf{B. Primary UV-only evaluation, Single-target U-Net}} \\*
Region & Channel & ICC(A,1) [95\% CI] & Bias [95\% CI] & SD [95\% CI] \\
\midrule
\endhead
\bottomrule
\endfoot
Forehead & R & 0.734 [0.726, 0.740] & 0.002 [0.001, 0.003] & 0.056 [0.055, 0.056] \\
Forehead & G & 0.858 [0.853, 0.863] & 0.000 [-0.001, 0.001] & 0.055 [0.054, 0.056] \\
Forehead & B & 0.873 [0.868, 0.877] & 0.001 [0.000, 0.002] & 0.051 [0.050, 0.051] \\
Forehead & Mean & 0.860 [0.856, 0.865] & 0.001 [0.000, 0.002] & 0.046 [0.046, 0.047] \\
Image-left cheek & R & 0.741 [0.733, 0.747] & 0.004 [0.003, 0.004] & 0.042 [0.042, 0.043] \\
Image-left cheek & G & 0.841 [0.835, 0.846] & 0.003 [0.002, 0.004] & 0.049 [0.048, 0.050] \\
Image-left cheek & B & 0.850 [0.844, 0.855] & 0.001 [0.000, 0.002] & 0.048 [0.047, 0.049] \\
Image-left cheek & Mean & 0.842 [0.837, 0.847] & 0.003 [0.002, 0.003] & 0.042 [0.041, 0.042] \\
\end{longtable}
\endgroup
\begingroup
\footnotesize
\setlength{\tabcolsep}{3pt}
\renewcommand{\arraystretch}{1.04}
\addtocounter{table}{-1}
\renewcommand{\theHtable}{revcont.rev-intensity.2}
\begin{longtable}{@{}llccc@{}}
\multicolumn{5}{@{}l}{\tablename~\thetable\ (continued)}\\
\toprule
\addlinespace[3pt]\multicolumn{5}{@{}l}{\textbf{B. Primary UV-only evaluation, Multi-target U-Net}} \\*
Region & Channel & ICC(A,1) [95\% CI] & Bias [95\% CI] & SD [95\% CI] \\
\midrule
\endfirsthead
\multicolumn{5}{@{}l}{\tablename~\thetable\ (continued)}\\
\toprule
\addlinespace[3pt]\multicolumn{5}{@{}l}{\textbf{B. Primary UV-only evaluation, Multi-target U-Net}} \\*
Region & Channel & ICC(A,1) [95\% CI] & Bias [95\% CI] & SD [95\% CI] \\
\midrule
\endhead
\bottomrule
\endfoot
Forehead & R & 0.723 [0.716, 0.730] & 0.007 [0.006, 0.008] & 0.056 [0.055, 0.057] \\
Forehead & G & 0.860 [0.855, 0.864] & 0.003 [0.002, 0.004] & 0.056 [0.055, 0.057] \\
Forehead & B & 0.872 [0.868, 0.877] & 0.008 [0.007, 0.009] & 0.051 [0.050, 0.052] \\
Forehead & Mean & 0.859 [0.854, 0.864] & 0.006 [0.005, 0.007] & 0.047 [0.046, 0.048] \\
Image-left cheek & R & 0.735 [0.727, 0.741] & 0.010 [0.009, 0.010] & 0.043 [0.042, 0.043] \\
Image-left cheek & G & 0.841 [0.835, 0.846] & 0.009 [0.009, 0.010] & 0.050 [0.049, 0.051] \\
Image-left cheek & B & 0.843 [0.838, 0.849] & 0.013 [0.012, 0.014] & 0.049 [0.048, 0.050] \\
Image-left cheek & Mean & 0.837 [0.832, 0.842] & 0.011 [0.010, 0.011] & 0.042 [0.042, 0.043] \\
\end{longtable}
\endgroup
\begingroup
\footnotesize
\setlength{\tabcolsep}{3pt}
\renewcommand{\arraystretch}{1.04}
\addtocounter{table}{-1}
\renewcommand{\theHtable}{revcont.rev-intensity.3}
\begin{longtable}{@{}llccc@{}}
\multicolumn{5}{@{}l}{\tablename~\thetable\ (continued)}\\
\toprule
\addlinespace[3pt]\multicolumn{5}{@{}l}{\textbf{B. Primary UV-only evaluation, U-Net++}} \\*
Region & Channel & ICC(A,1) [95\% CI] & Bias [95\% CI] & SD [95\% CI] \\
\midrule
\endfirsthead
\multicolumn{5}{@{}l}{\tablename~\thetable\ (continued)}\\
\toprule
\addlinespace[3pt]\multicolumn{5}{@{}l}{\textbf{B. Primary UV-only evaluation, U-Net++}} \\*
Region & Channel & ICC(A,1) [95\% CI] & Bias [95\% CI] & SD [95\% CI] \\
\midrule
\endhead
\bottomrule
\endfoot
Forehead & R & 0.650 [0.641, 0.658] & -0.019 [-0.020, -0.018] & 0.058 [0.057, 0.059] \\
Forehead & G & 0.849 [0.844, 0.854] & -0.009 [-0.010, -0.008] & 0.055 [0.054, 0.056] \\
Forehead & B & 0.864 [0.860, 0.868] & -0.009 [-0.009, -0.008] & 0.051 [0.050, 0.052] \\
Forehead & Mean & 0.842 [0.837, 0.846] & -0.012 [-0.013, -0.012] & 0.047 [0.046, 0.047] \\
Image-left cheek & R & 0.664 [0.655, 0.671] & -0.017 [-0.017, -0.016] & 0.044 [0.043, 0.044] \\
Image-left cheek & G & 0.825 [0.820, 0.831] & -0.009 [-0.010, -0.009] & 0.050 [0.049, 0.051] \\
Image-left cheek & B & 0.833 [0.827, 0.838] & -0.011 [-0.011, -0.010] & 0.049 [0.048, 0.050] \\
Image-left cheek & Mean & 0.817 [0.812, 0.822] & -0.012 [-0.013, -0.012] & 0.042 [0.042, 0.043] \\
\end{longtable}
\endgroup
\begingroup
\footnotesize
\setlength{\tabcolsep}{3pt}
\renewcommand{\arraystretch}{1.04}
\addtocounter{table}{-1}
\renewcommand{\theHtable}{revcont.rev-intensity.4}
\begin{longtable}{@{}llccc@{}}
\multicolumn{5}{@{}l}{\tablename~\thetable\ (continued)}\\
\toprule
\addlinespace[3pt]\multicolumn{5}{@{}l}{\textbf{B. Primary UV-only evaluation, Swin Transformer}} \\*
Region & Channel & ICC(A,1) [95\% CI] & Bias [95\% CI] & SD [95\% CI] \\
\midrule
\endfirsthead
\multicolumn{5}{@{}l}{\tablename~\thetable\ (continued)}\\
\toprule
\addlinespace[3pt]\multicolumn{5}{@{}l}{\textbf{B. Primary UV-only evaluation, Swin Transformer}} \\*
Region & Channel & ICC(A,1) [95\% CI] & Bias [95\% CI] & SD [95\% CI] \\
\midrule
\endhead
\bottomrule
\endfoot
Forehead & R & 0.464 [0.454, 0.473] & 0.002 [0.001, 0.003] & 0.073 [0.072, 0.074] \\
Forehead & G & 0.704 [0.696, 0.711] & -0.004 [-0.005, -0.003] & 0.076 [0.075, 0.077] \\
Forehead & B & 0.764 [0.758, 0.771] & -0.002 [-0.003, -0.002] & 0.066 [0.066, 0.067] \\
Forehead & Mean & 0.710 [0.703, 0.717] & -0.002 [-0.003, -0.001] & 0.064 [0.063, 0.065] \\
Image-left cheek & R & 0.443 [0.433, 0.453] & 0.006 [0.006, 0.007] & 0.057 [0.056, 0.058] \\
Image-left cheek & G & 0.655 [0.647, 0.663] & -0.007 [-0.008, -0.006] & 0.069 [0.068, 0.069] \\
Image-left cheek & B & 0.707 [0.700, 0.714] & -0.009 [-0.010, -0.009] & 0.063 [0.063, 0.064] \\
Image-left cheek & Mean & 0.662 [0.654, 0.670] & -0.003 [-0.004, -0.003] & 0.058 [0.057, 0.058] \\
\end{longtable}
\endgroup
\begingroup
\footnotesize
\setlength{\tabcolsep}{3pt}
\renewcommand{\arraystretch}{1.04}
\addtocounter{table}{-1}
\renewcommand{\theHtable}{revcont.rev-intensity.5}
\begin{longtable}{@{}llccc@{}}
\multicolumn{5}{@{}l}{\tablename~\thetable\ (continued)}\\
\toprule
\addlinespace[3pt]\multicolumn{5}{@{}l}{\textbf{B. Primary UV-only evaluation, Latent diffusion model}} \\*
Region & Channel & ICC(A,1) [95\% CI] & Bias [95\% CI] & SD [95\% CI] \\
\midrule
\endfirsthead
\multicolumn{5}{@{}l}{\tablename~\thetable\ (continued)}\\
\toprule
\addlinespace[3pt]\multicolumn{5}{@{}l}{\textbf{B. Primary UV-only evaluation, Latent diffusion model}} \\*
Region & Channel & ICC(A,1) [95\% CI] & Bias [95\% CI] & SD [95\% CI] \\
\midrule
\endhead
\bottomrule
\endfoot
Forehead & R & 0.384 [0.373, 0.395] & -0.012 [-0.013, -0.011] & 0.079 [0.078, 0.080] \\
Forehead & G & 0.604 [0.595, 0.613] & -0.008 [-0.009, -0.007] & 0.088 [0.087, 0.089] \\
Forehead & B & 0.654 [0.646, 0.662] & 0.001 [0.000, 0.002] & 0.080 [0.079, 0.081] \\
Forehead & Mean & 0.600 [0.592, 0.609] & -0.007 [-0.008, -0.006] & 0.074 [0.073, 0.075] \\
Image-left cheek & R & 0.379 [0.368, 0.391] & -0.001 [-0.002, 0.000] & 0.063 [0.062, 0.064] \\
Image-left cheek & G & 0.529 [0.518, 0.538] & 0.002 [0.001, 0.003] & 0.082 [0.081, 0.083] \\
Image-left cheek & B & 0.561 [0.551, 0.570] & 0.009 [0.008, 0.010] & 0.079 [0.078, 0.079] \\
Image-left cheek & Mean & 0.527 [0.517, 0.537] & 0.003 [0.002, 0.004] & 0.069 [0.068, 0.070] \\
\end{longtable}
\endgroup

\clearpage
\section{Object quantification and local detection}\label{sec:supp-objects}
\begingroup
\footnotesize
\setlength{\tabcolsep}{4pt}\setlength{\LTcapwidth}{.96\linewidth}
\renewcommand{\arraystretch}{0.99}
\begin{longtable}{@{}lrrr@{}}
\caption{Whole-face and regional UV object measurements. Whole-face estimates use 21,422 individuals. Brackets give paired 95\% confidence intervals (CIs). Area fractions are percentages of the valid facial area, with MAE in percentage points. Contrast burden is expressed in $10^{-3}$ encoded contrast units. The final block reports the range of regional ICC(A,1) estimates across the five models.}\label{tab:uv-object-quantification} \\
\toprule
Model & Reconstructed mean & MAE [95\% CI] & ICC(A,1) [95\% CI] \\
\midrule\endfirsthead
\multicolumn{4}{l}{\textbf{Table~\thetable\ (continued).} Whole-face and regional UV object measurements.} \\
\toprule
Model & Reconstructed mean & MAE [95\% CI] & ICC(A,1) [95\% CI] \\
\midrule\endhead
\bottomrule\endfoot
\addlinespace[.3em]\multicolumn{4}{l}{\textbf{Porphyrin ($P$), spot count. Measured mean 584.964}} \\*
Single-target U-Net & 55.390 & 534.863 [524.496, 545.410] & 0.103 [0.099, 0.107] \\
Multi-target U-Net & 75.148 & 519.282 [509.155, 529.537] & 0.127 [0.123, 0.131] \\
U-Net++ & 27.135 & 559.864 [549.056, 570.881] & 0.048 [0.046, 0.050] \\
Swin Transformer & 18.186 & 570.287 [559.215, 581.390] & 0.014 [0.013, 0.015] \\
Latent diffusion model & 198.143 & 508.175 [498.756, 518.167] & 0.161 [0.152, 0.171] \\
\addlinespace[.3em]\multicolumn{4}{l}{\textbf{Porphyrin ($P$), area fraction (\%). Measured mean 1.008}} \\*
Single-target U-Net & 0.430 & 0.819 [0.798, 0.841] & 0.377 [0.358, 0.395] \\
\end{longtable}
\endgroup

\clearpage
\begingroup
\footnotesize
\setlength{\tabcolsep}{4pt}\setlength{\LTcapwidth}{.96\linewidth}
\renewcommand{\arraystretch}{1.12}
\begin{longtable}{@{}lrrr@{}}
\caption{Local detection of porphyrin and UV spots. Each window was scored by its predicted signal area fraction. A positive window contained measured signal. Counts are pooled over the same 21,422 individuals. Brackets give paired 95\% CIs for the primary $64\times64$-pixel windows. The larger windows provide a scale sensitivity analysis.}\label{tab:uv-local-detection} \\
\toprule
Model & AUROC & Trapezoidal PR-AUC & Average precision \\
\midrule\endfirsthead
\multicolumn{4}{l}{\textbf{Table~\thetable\ (continued).} Local detection of porphyrin and UV spots.} \\
\toprule
Model & AUROC & Trapezoidal PR-AUC & Average precision \\
\midrule\endhead
\bottomrule\endfoot
\addlinespace[.3em]\multicolumn{4}{l}{\textbf{Porphyrin ($P$), $64\times64$ pixels. 831,303 / 3,252,732 positive windows (25.6\%)}} \\*
Single-target U-Net & 0.621 [0.619, 0.623] & 0.662 [0.659, 0.666] & 0.424 [0.420, 0.428] \\
Multi-target U-Net & 0.654 [0.652, 0.656] & 0.672 [0.668, 0.675] & 0.467 [0.462, 0.471] \\
U-Net++ & 0.574 [0.573, 0.575] & 0.640 [0.637, 0.643] & 0.360 [0.357, 0.364] \\
Swin Transformer & 0.546 [0.546, 0.547] & 0.566 [0.562, 0.570] & 0.314 [0.311, 0.317] \\
Latent diffusion model & 0.669 [0.667, 0.671] & 0.551 [0.547, 0.557] & 0.450 [0.446, 0.455] \\
\addlinespace[.3em]\multicolumn{4}{l}{\textbf{UV spots ($D$), $64\times64$ pixels. 2,220,611 / 3,252,732 positive windows (68.3\%)}} \\*
Single-target U-Net & 0.774 [0.772, 0.775] & 0.881 [0.879, 0.882] & 0.846 [0.844, 0.847] \\
\end{longtable}
\endgroup

\clearpage
\section{Spatial localization}\label{sec:supp-localization}
\begingroup
\footnotesize
\setlength{\tabcolsep}{4pt}\setlength{\LTcapwidth}{.96\linewidth}
\renewcommand{\arraystretch}{1.12}
\begin{longtable}{@{}lrrrrr@{}}
\caption{Spatial matching of porphyrin and UV spots. At a 5-pixel centroid tolerance, the entries give the mean and paired 95\% CI. Centre error is the mean distance in pixels among matched objects. Conditional random centres preserve each model's predicted count in each anatomical region. For every endpoint, the eligible count is 21,422 less the corresponding unavailable count. For centre error this equals the number of individuals with at least one match. Recall is also compared across three matching tolerances.}\label{tab:uv-localization} \\
\toprule
Endpoint & \shortstack{Single-target\\U-Net} & \shortstack{Multi-target\\U-Net} & U-Net++ & \shortstack{Swin\\Transformer} & \shortstack{Latent diffusion\\model} \\
\midrule\endfirsthead
\multicolumn{6}{l}{\textbf{Table~\thetable\ (continued).} Spatial matching of porphyrin and UV spots.} \\
\toprule
Endpoint & \shortstack{Single-target\\U-Net} & \shortstack{Multi-target\\U-Net} & U-Net++ & \shortstack{Swin\\Transformer} & \shortstack{Latent diffusion\\model} \\
\midrule\endhead
\bottomrule\endfoot
\addlinespace[.3em]\multicolumn{6}{l}{\textbf{Porphyrin ($P$), model estimates at 5 pixels}} \\*
Dice & \shortstack[r]{0.039\\ {\scriptsize [0.038, 0.039]}} & \shortstack[r]{0.049\\ {\scriptsize [0.048, 0.050]}} & \shortstack[r]{0.023\\ {\scriptsize [0.023, 0.024]}} & \shortstack[r]{0.012\\ {\scriptsize [0.011, 0.012]}} & \shortstack[r]{0.027\\ {\scriptsize [0.026, 0.027]}} \\
Precision & \shortstack[r]{0.416\\ {\scriptsize [0.411, 0.420]}} & \shortstack[r]{0.376\\ {\scriptsize [0.372, 0.380]}} & \shortstack[r]{0.438\\ {\scriptsize [0.433, 0.443]}} & \shortstack[r]{0.354\\ {\scriptsize [0.349, 0.359]}} & \shortstack[r]{0.241\\ {\scriptsize [0.238, 0.244]}} \\
Recall & \shortstack[r]{0.037\\ {\scriptsize [0.036, 0.038]}} & \shortstack[r]{0.051\\ {\scriptsize [0.050, 0.052]}} & \shortstack[r]{0.022\\ {\scriptsize [0.021, 0.023]}} & \shortstack[r]{0.018\\ {\scriptsize [0.018, 0.019]}} & \shortstack[r]{0.092\\ {\scriptsize [0.091, 0.094]}} \\
F1 & \shortstack[r]{0.054\\ {\scriptsize [0.053, 0.055]}} & \shortstack[r]{0.070\\ {\scriptsize [0.070, 0.071]}} & \shortstack[r]{0.034\\ {\scriptsize [0.034, 0.035]}} & \shortstack[r]{0.025\\ {\scriptsize [0.024, 0.026]}} & \shortstack[r]{0.082\\ {\scriptsize [0.081, 0.083]}} \\
Centre error (px) & \shortstack[r]{2.888\\ {\scriptsize [2.878, 2.897]}} & \shortstack[r]{2.917\\ {\scriptsize [2.909, 2.926]}} & \shortstack[r]{2.894\\ {\scriptsize [2.883, 2.905]}} & \shortstack[r]{2.962\\ {\scriptsize [2.949, 2.974]}} & \shortstack[r]{2.987\\ {\scriptsize [2.980, 2.995]}} \\
\addlinespace[.3em]\multicolumn{6}{l}{\textbf{Porphyrin ($P$), random centres estimates at 5 pixels}} \\*
Precision & \shortstack[r]{0.131\\ {\scriptsize [0.129, 0.133]}} & \shortstack[r]{0.121\\ {\scriptsize [0.120, 0.123]}} & \shortstack[r]{0.144\\ {\scriptsize [0.142, 0.146]}} & \shortstack[r]{0.111\\ {\scriptsize [0.109, 0.114]}} & \shortstack[r]{0.088\\ {\scriptsize [0.086, 0.089]}} \\
\end{longtable}
\endgroup

\clearpage
\section{Sensitivity to displacement and blur}\label{sec:supp-alignment}
\begingroup
\footnotesize
\setlength{\tabcolsep}{4pt}\setlength{\LTcapwidth}{.96\linewidth}
\renewcommand{\arraystretch}{1.12}
\begin{longtable}{@{}lrrrrr@{}}
\caption{Effects of translation correction, imposed shifts and Gaussian smoothing. On the common domain after exclusion of a 26-pixel border, $P$, $D$ and $O$ included 21,379, 21,418 and 21,422 individuals, respectively. The optimal translation minimized full-face L1 over 121 integer offsets within $\pm5$ pixels on each axis. For imposed shifts, the four axial directions were averaged within each individual. The comparison uses predicted images with Gaussian $\sigma=0$, 0.5, 1, 2 or 4 pixels and shifts of 0, 1, 2, 3 or 5 pixels. Zero smoothing uses the original prediction.}\label{tab:uv-spatial-controls} \\
\toprule
Region and condition & \shortstack{Single-target\\U-Net} & \shortstack{Multi-target\\U-Net} & U-Net++ & \shortstack{Swin\\Transformer} & \shortstack{Latent diffusion\\model} \\
\midrule\endfirsthead
\multicolumn{6}{l}{\textbf{Table~\thetable\ (continued).} Effects of translation correction, imposed shifts and Gaussian smoothing.} \\
\toprule
Region and condition & \shortstack{Single-target\\U-Net} & \shortstack{Multi-target\\U-Net} & U-Net++ & \shortstack{Swin\\Transformer} & \shortstack{Latent diffusion\\model} \\
\midrule\endhead
\bottomrule\endfoot
\addlinespace[.3em]\multicolumn{6}{l}{\textbf{Regional L1 before and after individually optimized translation (mean $\pm$ SD)}} \\*
$P$, original & 0.088 $\pm$ 0.031 & 0.086 $\pm$ 0.031 & 0.097 $\pm$ 0.035 & 0.099 $\pm$ 0.035 & 0.112 $\pm$ 0.038 \\
$P$, corrected & 0.088 $\pm$ 0.031 & 0.086 $\pm$ 0.031 & 0.097 $\pm$ 0.035 & 0.099 $\pm$ 0.035 & 0.113 $\pm$ 0.039 \\
$D$, original & 0.043 $\pm$ 0.020 & 0.046 $\pm$ 0.022 & 0.040 $\pm$ 0.018 & 0.054 $\pm$ 0.028 & 0.061 $\pm$ 0.030 \\
$D$, corrected & 0.043 $\pm$ 0.021 & 0.046 $\pm$ 0.022 & 0.040 $\pm$ 0.019 & 0.054 $\pm$ 0.029 & 0.061 $\pm$ 0.031 \\
$O$, original & 0.041 $\pm$ 0.018 & 0.043 $\pm$ 0.018 & 0.042 $\pm$ 0.019 & 0.053 $\pm$ 0.023 & 0.061 $\pm$ 0.027 \\
$O$, corrected & 0.041 $\pm$ 0.018 & 0.042 $\pm$ 0.018 & 0.042 $\pm$ 0.019 & 0.053 $\pm$ 0.023 & 0.061 $\pm$ 0.027 \\
$F$, original & 0.042 $\pm$ 0.018 & 0.043 $\pm$ 0.018 & 0.043 $\pm$ 0.019 & 0.053 $\pm$ 0.023 & 0.062 $\pm$ 0.027 \\
\end{longtable}
\endgroup

\clearpage
\section{Predictive uncertainty, interval calibration and screening}\label{sec:supp-uncertainty}
\begingroup
\small
\setlength{\tabcolsep}{10.5pt}
\setlength{\LTcapwidth}{\textwidth}
\begin{longtable}{@{}lrrrrrrrr@{}}
\caption{Regional predicted uncertainty and calibration of UV intensity intervals. Raw Gaussian intervals are compared with split conformal intervals.}\label{tab:uncertainty-calibration}\\
\toprule
 & \multicolumn{2}{c}{Mean $\sigma$} & \multicolumn{2}{c}{Spearman $\rho$} & \multicolumn{2}{c}{Joint coverage (\%)} & \multicolumn{2}{c}{Mean width in $F$} \\
\cmidrule(lr){2-3}\cmidrule(lr){4-5}\cmidrule(lr){6-7}\cmidrule(l){8-9}
Model & $P$ & $D$ & $P$ & $D$ & Raw & Calibrated & Raw & Calibrated \\
\midrule
\endfirsthead
\multicolumn{9}{@{}l}{\tablename~\thetable\ (continued)}\\
\toprule
 & \multicolumn{2}{c}{Mean $\sigma$} & \multicolumn{2}{c}{Spearman $\rho$} & \multicolumn{2}{c}{Joint coverage (\%)} & \multicolumn{2}{c}{Mean width in $F$} \\
\cmidrule(lr){2-3}\cmidrule(lr){4-5}\cmidrule(lr){6-7}\cmidrule(l){8-9}
Model & $P$ & $D$ & $P$ & $D$ & Raw & Calibrated & Raw & Calibrated \\
\midrule
\endhead
\bottomrule
\endfoot
\bottomrule
\multicolumn{9}{@{}p{\textwidth}@{}}{\footnotesize $P$ denotes porphyrin regions and $D$ UV-spot regions. Mean predicted standard deviation ($\sigma$) was evaluated in 21,379 individuals for $P$ and 21,418 for $D$. Spearman $\rho$ relates $\sigma$ to absolute pixel error within each individual's region and is averaged over individuals with a defined correlation (21,370 for $P$ and 21,418 for $D$). Interval calibration used 10,712 individuals and evaluation used a separate 10,710. Joint coverage is the proportion of individuals with at least 95\% weighted channel-intensity coverage in every nonempty region among $P$, $D$, other valid skin ($O$), and the full valid face ($F$). Width is the mean full-face interval width before clipping, in the same units as image intensities normalized to $[0,1]$.}\\
\endlastfoot
Single-target U-Net & 0.0758 & 0.0547 & $-0.054$ & $0.298$ & 7.29 & 94.79 & 0.213 & 0.810 \\
Multi-target U-Net & 0.0873 & 0.0640 & $-0.017$ & $0.313$ & 14.45 & 94.84 & 0.249 & 0.770 \\
U-Net++ & 0.0716 & 0.0516 & $-0.047$ & $0.249$ & 3.30 & 94.72 & 0.202 & 0.807 \\
Swin Transformer & 0.0998 & 0.0774 & $-0.053$ & $0.340$ & 16.06 & 94.47 & 0.297 & 0.831 \\
Latent diffusion model & 0.1001 & 0.0891 & $0.005$ & $0.284$ & 12.51 & 94.80 & 0.350 & 1.123 \\
\end{longtable}
\endgroup

\begingroup
\footnotesize
\renewcommand{\arraystretch}{0.96}
\setlength{\tabcolsep}{13.5pt}
\setlength{\LTcapwidth}{\textwidth}
\begin{longtable}{@{}llrrrr@{}}
\caption{Whole-face spot counts and regional UV intensity after uncertainty screening. At 80\% retention, each model retained the same 8,546 of its 10,682 eligible individuals for both tasks and signals.}\label{tab:uncertainty-screening}\\
\toprule
\endfirsthead
\multicolumn{6}{@{}l}{\tablename~\thetable\ (continued)}\\
\toprule
Model & Signal & \shortstack[r]{MAE\\All} & \shortstack[r]{MAE\\Retained} & \shortstack[r]{MAE reduction (\%)\\{[95\% CI]}} & \shortstack[r]{Standardized reduction (\%)\\{[95\% CI]}} \\
\midrule
\endhead
\bottomrule
\endfoot
\bottomrule
\multicolumn{6}{@{}p{\textwidth}@{}}{\footnotesize $P$ denotes porphyrin signals and $D$ UV spots. Mean absolute error (MAE) reduction is $100(1-\mathrm{MAE}_{\mathrm{retained}}/\mathrm{MAE}_{\mathrm{all}})$. For the count sensitivity analysis, participants were grouped by quartiles of measured whole-face count for each signal. The retained mean errors within the four strata were weighted by their respective proportions in the full eligible group. The 95\% confidence intervals (CIs) are percentile intervals from 4,000 paired bootstrap samples of individuals, with rankings recomputed within each sample and the original quartile boundaries held fixed for standardization.}\\
\endlastfoot
\multicolumn{6}{@{}l}{\textbf{Whole-face count MAE reduction (\%) across five models, median [minimum, maximum]}} \\*
\multicolumn{2}{@{}l}{Individuals retained} & \multicolumn{2}{r}{Porphyrin spots ($P$)} & \multicolumn{2}{r@{}}{UV spots ($D$)} \\*
\multicolumn{2}{@{}l}{50\% ($n$ = 5,341)} & \multicolumn{2}{r}{$35.81\;[8.47, 47.14]$} & \multicolumn{2}{r@{}}{$11.26\;[7.25, 20.49]$} \\*
\multicolumn{2}{@{}l}{80\% ($n$ = 8,546)} & \multicolumn{2}{r}{$15.42\;[4.79, 23.07]$} & \multicolumn{2}{r@{}}{$4.00\;[3.02, 9.15]$} \\*
\multicolumn{2}{@{}l}{90\% ($n$ = 9,614)} & \multicolumn{2}{r}{$7.89\;[2.72, 13.40]$} & \multicolumn{2}{r@{}}{$1.93\;[1.80, 5.07]$} \\*
\multicolumn{2}{@{}l}{100\% ($n$ = 10,682), baseline} & \multicolumn{2}{r}{$0.00\;[0.00, 0.00]$} & \multicolumn{2}{r@{}}{$0.00\;[0.00, 0.00]$} \\
\midrule
Model & Signal & \shortstack[r]{MAE\\All} & \shortstack[r]{MAE\\Retained} & \shortstack[r]{MAE reduction (\%)\\{[95\% CI]}} & \shortstack[r]{Standardized reduction (\%)\\{[95\% CI]}} \\
\midrule
\multicolumn{6}{@{}l}{\textbf{Whole-face spot count (MAE in spots per individual)}} \\
\end{longtable}
\endgroup

\begingroup
\small
\setlength{\tabcolsep}{10.5pt}
\setlength{\LTcapwidth}{\textwidth}
\begin{longtable}{@{}llrrrrr@{}}
\caption{Secondary outcomes after retaining the 80\% of individuals with the lowest mean full-face uncertainty. Each model used the same individuals as in Table~\ref{tab:uncertainty-screening} for both UV signals.}\label{tab:uncertainty-secondary}\\
\toprule
Model & Signal & \shortstack[r]{Evaluable $n$\\All} & \shortstack[r]{Evaluable $n$\\Retained} & All & Retained & Change [95\% CI] \\
\midrule
\endfirsthead
\multicolumn{7}{@{}l}{\tablename~\thetable\ (continued)}\\
\toprule
Model & Signal & \shortstack[r]{Evaluable $n$\\All} & \shortstack[r]{Evaluable $n$\\Retained} & All & Retained & Change [95\% CI] \\
\midrule
\endhead
\bottomrule
\endfoot
\bottomrule
\multicolumn{7}{@{}p{\textwidth}@{}}{\footnotesize Area fraction is the proportion of the valid face occupied by the corresponding signal. MAE is reported in percentage points of valid facial area, and its relative reduction in percent. For localization, F1 was calculated for each individual using a 5-pixel centroid tolerance on the $1024\times1024$ grid. F1 was undefined when neither image had a detection and zero when only one did. Counts give the individuals contributing to each mean after screening. F1 change is the retained mean minus the full-group mean, in absolute F1 units. Positive changes denote lower area-fraction MAE or higher localization F1. The 95\% confidence intervals use 4,000 paired bootstrap samples of individuals with re-ranking in each sample.}\\
\endlastfoot
\multicolumn{7}{@{}l}{\textbf{Area-fraction MAE (percentage points) and relative error reduction (\%)}} \\*
Single-target U-Net & $P$ & 10,682 & 8,546 & 0.829 & 0.595 & $28.16\;[26.06, 30.40]$ \\*
 & $D$ & 10,682 & 8,546 & 1.412 & 1.394 & $1.29\;[0.59, 2.00]$ \\
\addlinespace[2pt]
Multi-target U-Net & $P$ & 10,682 & 8,546 & 0.852 & 0.663 & $22.15\;[19.92, 24.32]$ \\*
 & $D$ & 10,682 & 8,546 & 1.529 & 1.491 & $2.46\;[1.69, 3.23]$ \\
\addlinespace[2pt]
U-Net++ & $P$ & 10,682 & 8,546 & 0.921 & 0.656 & $28.75\;[26.08, 30.68]$ \\*
 & $D$ & 10,682 & 8,546 & 1.397 & 1.370 & $1.93\;[1.21, 2.78]$ \\
\addlinespace[2pt]
Swin Transformer & $P$ & 10,682 & 8,546 & 0.988 & 0.873 & $11.62\;[9.61, 13.71]$ \\
\end{longtable}
\endgroup

\bibliographystyle{IEEEtran}
\bibliography{refs}